\documentclass[11pt]{article}
\usepackage[preprint]{acl}
\usepackage{times}
\usepackage{latexsym}
\usepackage[T1]{fontenc}
\usepackage[utf8]{inputenc}
\usepackage{microtype,booktabs,graphicx,amsmath,amssymb,xcolor}
\usepackage{placeins,enumitem,array,colortbl}
\makeatletter\g@addto@macro\UrlBreaks{\do\-}\makeatother  
\graphicspath{{figures/}}
\newcommand{\DecGemma}{+0.02}
\newcommand{\DecGptLow}{+0.10}
\newcommand{\DecGptMed}{+0.06}

\newcommand{\DivBeforePct}{99}
\newcommand{\DivMedianKaty}{71}
\newcommand{\DivMedianWPtwo}{44}
\newcommand{\DoseScaleMath}{12}
\newcommand{\DoseScaleQwen}{5}

\newcommand{\DwcPctMath}{23}
\newcommand{\DwcPctQwen}{11}

\newcommand{\EarlyPctMath}{13}
\newcommand{\EarlyPctQwen}{5}
\newcommand{\EthreeMath}{4.20}
\newcommand{\EthreeQwen}{4.50}
\newcommand{\LatePctMath}{44}
\newcommand{\LatePctQwen}{29}

\newcommand{\ListedWrongHi}{89}
\newcommand{\ListedWrongLo}{63}
\newcommand{\MathAccNone}{0.59}
\newcommand{\MathAccVtwo}{0.97}

\newcommand{\MathGsmD}{\ensuremath{-}1.0}

\newcommand{\MathLopoNone}{83}
\newcommand{\MathLopoV}{9}
\newcommand{\MathMarkerNone}{0.44}
\newcommand{\MathMarkerRand}{0.45}
\newcommand{\MathMarkerVtwo}{0.03}
\newcommand{\MathMultiD}{\ensuremath{-}1.7}
\newcommand{\MathVllmMarkerNone}{0.43}
\newcommand{\MathVllmMarkerV}{0.11}
\newcommand{\QwenAccNone}{0.53}

\newcommand{\QwenAccVfour}{0.70}

\newcommand{\QwenDirectListedWrong}{89}

\newcommand{\QwenEightGsmD}{\ensuremath{-}5.8}
\newcommand{\QwenGsmD}{+0.8}

\newcommand{\QwenMarkerNone}{0.46}
\newcommand{\QwenMarkerRandeight}{0.65}
\newcommand{\QwenMarkerVeight}{0.02}
\newcommand{\QwenMarkerVfour}{0.18}

\newcommand{\QwenMultiD}{\ensuremath{-}0.7}

\newcommand{\RhoGateAll}{+0.38}
\newcommand{\RhoGateAllP}{0.002}

\newcommand{\RhoGateNoneWithin}{+0.63}

\newcommand{\RhoSalMath}{\ensuremath{-}0.43}
\newcommand{\RhoSalPMath}{0.002}

\newcommand{\RhoSalQwen}{\ensuremath{-}0.21}
\newcommand{\WPthreeExplDelibHi}{14}
\newcommand{\WPthreeExplDelibLo}{12}
\newcommand{\WPthreeExplGemma}{58}
\newcommand{\WPthreeExplOssLow}{47}
\newcommand{\WPthreeExplQwen}{87}
\newcommand{\WPthreeGemmaInverse}{37}
\newcommand{\WPthreeMatchedHi}{8}
\newcommand{\WPthreeMathMatched}{57}
\newcommand{\WPthreeMathReq}{36}
\newcommand{\WPthreeReqHi}{99}
\newcommand{\WPthreeReqLo}{65}
\newcommand{\WPtwoConvHi}{38.4}
\newcommand{\WPtwoConvLo}{8.6}
\newcommand{\WPtwoCtlHi}{3.2}
\newcommand{\WPtwoMathInFt}{91}

\newcommand{\AmpHi}{57}
\newcommand{\AmpLo}{44}
\newcommand{\AttnRatioHi}{21}
\newcommand{\AttnRatioLo}{5}
\newcommand{\CfLocQwenBase}{0.17}
\newcommand{\CfLocQwenFirst}{0.73}
\newcommand{\CfNamQwenBase}{0.18}
\newcommand{\CfNamQwenFirst}{0.00}

\newcommand{\CfSitGemmaBase}{0.65}
\newcommand{\CfSitGemmaFirst}{0.12}
\newcommand{\CfSitQwenBase}{0.89}
\newcommand{\CfSitQwenFirst}{0.48}
\newcommand{\CfUnitQwenBase}{0.29}
\newcommand{\CfUnitQwenFirst}{0.52}
\newcommand{\ChainAmpHold}{2}
\newcommand{\ChainAmpN}{6}
\newcommand{\ChainAssumeBackfires}{5}
\newcommand{\ChainBEligible}{5}
\newcommand{\ChainBHold}{2}
\newcommand{\ChainCodeBase}{0.56}
\newcommand{\ChainCodeDpo}{0.17}
\newcommand{\ChainCodeFact}{0.01}
\newcommand{\ChainCodeSft}{0.45}
\newcommand{\ChainDpoHold}{1}
\newcommand{\ChainDpoN}{5}
\newcommand{\ChainFactBackfires}{4}
\newcommand{\ChainFactBeatsRule}{6}
\newcommand{\ChainFactLower}{7}
\newcommand{\ChainGPuzLic}{12}
\newcommand{\ChainGPuzNone}{0.308}
\newcommand{\ChainGPuzUse}{0.232}
\newcommand{\ChainKoTenHold}{0}
\newcommand{\ChainKoTenN}{6}
\newcommand{\ChainLocBase}{0.17}
\newcommand{\ChainLocGemmaBase}{0.28}
\newcommand{\ChainLocGemmaRule}{0.67}
\newcommand{\ChainLocRule}{0.66}
\newcommand{\ChainMPuzNone}{0.138}
\newcommand{\ChainMPuzUse}{0.147}
\newcommand{\ChainNamesDpo}{0.096}
\newcommand{\ChainNamesKoTenDrop}{44}
\newcommand{\ChainNamesKoTenLic}{36}
\newcommand{\ChainNamesSft}{0.019}
\newcommand{\ChainOnlyGivenLower}{8}
\newcommand{\ChainPhraseN}{11}
\newcommand{\ChainQLocNone}{0.118}
\newcommand{\ChainQLocRand}{0.132}
\newcommand{\ChainQLocUse}{0.090}
\newcommand{\ChainQPuzEarly}{0.42}
\newcommand{\ChainQPuzLic}{-3.6}
\newcommand{\ChainQPuzNone}{0.152}
\newcommand{\ChainQPuzPairs}{240}
\newcommand{\ChainQPuzRand}{0.161}
\newcommand{\ChainQPuzUse}{0.067}

\newcommand{\ChainRuleHelps}{8}
\newcommand{\ChainSitBase}{0.89}
\newcommand{\ChainSitFact}{0.21}
\newcommand{\ChainSitRule}{0.61}

\newcommand{\CjLocQwenLic}{0.89}
\newcommand{\CjLocQwenTrap}{1.00}
\newcommand{\CjPuzQwenLic}{0.03}
\newcommand{\CjSitQwenLic}{0.53}
\newcommand{\CjSitQwenTrap}{0.65}

\newcommand{\CjUnitGemmaTrap}{0.00}
\newcommand{\ConsRight}{0.96}
\newcommand{\ConsUnitsHi}{0.60}
\newcommand{\ConsUnitsLo}{0.38}
\newcommand{\ConsWrong}{0.93}
\newcommand{\DNeedNamQwen}{0.10}

\newcommand{\DemoCodeCheck}{0.29}
\newcommand{\DemoCodeCtrl}{0.56}
\newcommand{\DemoCodeLicCheck}{0.82}
\newcommand{\DemoCodePlain}{0.56}
\newcommand{\DemoFrameCheck}{0.00}
\newcommand{\DemoFrameCtrl}{0.30}

\newcommand{\DemoSitCheck}{0.62}
\newcommand{\DemoSitCtrl}{0.83}
\newcommand{\DemoSitLicCheck}{0.78}
\newcommand{\DemoSitLicCtrl}{0.96}

\newcommand{\DiscMathDisc}{0.207}
\newcommand{\DiscMathMixed}{0.065}
\newcommand{\DiscN}{14}
\newcommand{\DiscUpN}{9}
\newcommand{\EffortLow}{0.034}
\newcommand{\EffortMed}{0.065}
\newcommand{\EtwobNMath}{32}
\newcommand{\EtwobNQwen}{48}
\newcommand{\EtwobRhoMath}{+0.45}
\newcommand{\EtwobRhoQwen}{-0.42}

\newcommand{\FamDecGemma}{0.000}
\newcommand{\FamDecQwen}{0.017}
\newcommand{\FamFramesHi}{16}
\newcommand{\FamFramesLo}{6}
\newcommand{\FamGemmaPuzKo}{0.40}
\newcommand{\FamGemmaPuzNone}{0.31}
\newcommand{\FamGemmaPuzRand}{0.19}

\newcommand{\FamNamesLicDrop}{20}
\newcommand{\FamNamesStated}{0.006}
\newcommand{\FamNamesTrap}{0.18}
\newcommand{\FamOverlapMax}{2}
\newcommand{\FamOwnBest}{2}
\newcommand{\FamUnitKoGemmaKo}{0.005}
\newcommand{\FamUnitKoGemmaNone}{0.120}
\newcommand{\FamUnitKoGemmaRand}{0.173}
\newcommand{\FamUnitKoMathKo}{0.004}
\newcommand{\FamUnitKoMathNone}{0.076}
\newcommand{\FamUnitKoMathRand}{0.082}
\newcommand{\FamUnitKoQwenKo}{0.091}
\newcommand{\FamUnitKoQwenNone}{0.299}
\newcommand{\FamUnitKoQwenRand}{0.298}
\newcommand{\FamUnitOnSit}{9}
\newcommand{\GateMathDisc}{18}
\newcommand{\GateMathInv}{0}
\newcommand{\GateMathList}{87}
\newcommand{\GateMathMixed}{75}
\newcommand{\GateMathStated}{29}
\newcommand{\GateQwenDisc}{12}
\newcommand{\GateQwenInv}{0}
\newcommand{\GateQwenList}{43}
\newcommand{\GateQwenMixed}{60}
\newcommand{\GateQwenStated}{10}
\newcommand{\GemmaMixedDrop}{39}

\newcommand{\HeadsMathTopOne}{0.39}
\newcommand{\HeadsMathTopOneName}{L18H15}

\newcommand{\HeadsQwenTopOne}{0.41}
\newcommand{\HeadsQwenTopOneName}{L22H4}

\newcommand{\InvHi}{7.3}
\newcommand{\InvLo}{1.7}

\newcommand{\KoDevMathKo}{0.031}

\newcommand{\KoDevMathNone}{0.098}

\newcommand{\KoDevQwenKo}{0.234}

\newcommand{\KoDevQwenNone}{0.576}

\newcommand{\KoGemmaCapWorst}{-2.3}
\newcommand{\KoGemmaMixedKo}{0.003}
\newcommand{\KoGemmaMixedNone}{0.150}
\newcommand{\KoGemmaMixedRand}{0.176}
\newcommand{\KoGemmaStatedDrop}{50}

\newcommand{\KoMathCapWorst}{-2.0}
\newcommand{\KoMathMixedKo}{0.003}
\newcommand{\KoMathMixedNone}{0.081}
\newcommand{\KoMathMixedRand}{0.082}
\newcommand{\KoMathStatedDrop}{29}

\newcommand{\KoQwenCapWorst}{-3.0}
\newcommand{\KoQwenMixedKo}{0.103}
\newcommand{\KoQwenMixedNone}{0.286}
\newcommand{\KoQwenMixedRand}{0.316}
\newcommand{\KoQwenStatedDrop}{28}
\newcommand{\KoTenGemmaTwentySevenDrop}{77}
\newcommand{\KoTenOlmoDrop}{44}
\newcommand{\KoTenQwenFourteenDrop}{71}
\newcommand{\LadderN}{14}
\newcommand{\ListHi}{3.5}
\newcommand{\ListLo}{1.1}

\newcommand{\ManSeenCond}{0.11}
\newcommand{\ManSeenCtrl}{0.20}
\newcommand{\ManUnseenCond}{0.57}
\newcommand{\ManUnseenCtrl}{0.60}
\newcommand{\PatchGemmaDepth}{51}
\newcommand{\PatchMathDepth}{67}
\newcommand{\PatchQwenDepth}{57}
\newcommand{\PathDirectHi}{0.14}
\newcommand{\PathDirectLo}{0.05}
\newcommand{\PathJointHi}{0.78}
\newcommand{\PathJointLo}{0.59}
\newcommand{\PathPatHi}{0.52}
\newcommand{\PathPatLo}{0.42}
\newcommand{\PathValHi}{0.53}
\newcommand{\PathValLo}{0.43}

\newcommand{\PfourCFMathCf}{0.944}
\newcommand{\PfourCFMathReal}{0.997}
\newcommand{\PfourCFPairs}{49}

\newcommand{\PfourDecThreeLow}{+0.094}
\newcommand{\PfourDecThreeMed}{+0.037}
\newcommand{\PfourDecTwoLow}{+0.005}
\newcommand{\PfourDecTwoMed}{+0.001}
\newcommand{\PfourFrames}{48}
\newcommand{\PfourJudgeAgree}{0.95}
\newcommand{\PfourJudgeKappa}{0.92}
\newcommand{\PfourJudged}{3,371}
\newcommand{\PfourMined}{41,479}
\newcommand{\PfourNGemmaAcc}{0.89}
\newcommand{\PfourNGemmaCtrlAcc}{0.94}
\newcommand{\PfourNGemmaDefault}{0.5}
\newcommand{\PfourNMathAcc}{0.90}
\newcommand{\PfourNMathCtrlAcc}{0.94}
\newcommand{\PfourNMathDefault}{0.0}
\newcommand{\PfourNOverride}{138}
\newcommand{\PfourNQwenAcc}{0.85}
\newcommand{\PfourNQwenCtrlAcc}{0.93}
\newcommand{\PfourNQwenDefault}{0.2}
\newcommand{\PfourNaturalTraps}{1}
\newcommand{\PfourSGemmaDrop}{74}
\newcommand{\PfourSGemmaFrames}{26}

\newcommand{\PfourSGemmaOverlap}{4}
\newcommand{\PfourSGemmaStatedDrop}{51}
\newcommand{\PfourSMathDrop}{89}

\newcommand{\PfourSMathOverlap}{5}
\newcommand{\PfourSMathStatedDrop}{28}
\newcommand{\PfourSQwenDrop}{56}
\newcommand{\PfourSQwenFrames}{41}

\newcommand{\PfourSQwenOverlap}{4}
\newcommand{\PfourSQwenStatedDrop}{24}
\newcommand{\PfourSources}{7}

\newcommand{\PoneLogFactorHi}{-0.79}
\newcommand{\PoneLogFactorLo}{-0.02}
\newcommand{\PoneLogFactorNeg}{8}
\newcommand{\PoneN}{8}
\newcommand{\PoneNPos}{6}
\newcommand{\PoneP}{0.14}
\newcommand{\ProcLo}{0.83}
\newcommand{\ProxSitAccCheck}{0.53}
\newcommand{\ProxSitAccNo}{0.28}
\newcommand{\ProxSitShareDirect}{0.05}
\newcommand{\ProxSitShareThink}{0.46}

\newcommand{\PsixKFiveHold}{6}
\newcommand{\PsixKFiveN}{12}
\newcommand{\PsixKFourHold}{2}
\newcommand{\PsixKFourN}{12}

\newcommand{\PsixKOneN}{12}

\newcommand{\PsixKTwoHold}{2}
\newcommand{\PsixKTwoN}{12}

\newcommand{\PthrMathAcEarly}{0.017}

\newcommand{\PthrMathAcLate}{0.077}
\newcommand{\PthrMathAcNone}{0.079}

\newcommand{\PthrMathDivPct}{98}
\newcommand{\PthrPartsHi}{1.00}
\newcommand{\PthrPartsLo}{0.88}
\newcommand{\PthrQwenAcEarly}{0.135}

\newcommand{\PthrQwenAcLate}{0.306}
\newcommand{\PthrQwenAcNone}{0.296}

\newcommand{\PthrQwenDivPct}{100}

\newcommand{\PthreeBaseLoad}{0.82}
\newcommand{\PthreeBaseVeh}{0.85}
\newcommand{\PthreeHoldCar}{4}
\newcommand{\PthreeHoldLoad}{1}
\newcommand{\PthreeHoldVeh}{2}

\newcommand{\PthreeListLoad}{0.48}
\newcommand{\PthreeListVeh}{0.51}
\newcommand{\PthreeNCar}{6}
\newcommand{\PthreeNLoad}{6}
\newcommand{\PthreeNVeh}{6}

\newcommand{\PtwoMathGsmD}{-1.5}
\newcommand{\PtwoMathMarkerNone}{0.32}
\newcommand{\PtwoMathMarkerUse}{0.05}

\newcommand{\PtwoQwenGsmD}{-0.5}
\newcommand{\PtwoQwenMarkerNone}{0.59}
\newcommand{\PtwoQwenMarkerUse}{0.32}

\newcommand{\ReadAllHold}{all}
\newcommand{\ReadCells}{6}
\newcommand{\ReadRhoHi}{0.73}
\newcommand{\ReadRhoLo}{0.42}
\newcommand{\RemAssumeHi}{1.7}
\newcommand{\RemAssumeLo}{1.2}
\newcommand{\RemConvGemmaDrop}{59}
\newcommand{\RemConvMathRise}{27}
\newcommand{\RemConvQwenDrop}{61}
\newcommand{\RemFactHi}{2.7}
\newcommand{\RemFactLo}{1.1}
\newcommand{\RemOnlyMaxDrop}{24}

\newcommand{\SaeTopThirty}{10}
\newcommand{\ScaleNamEight}{0.10}
\newcommand{\ScaleNamThirtyTwo}{0.53}
\newcommand{\ScaleQwenEight}{0.302}
\newcommand{\ScaleQwenFourteen}{0.257}
\newcommand{\ScaleQwenThirtyTwo}{0.409}

\newcommand{\SitEarly}{0.77}
\newcommand{\SitErrNone}{0.88}
\newcommand{\SitErrRand}{0.71}
\newcommand{\SitErrUse}{0.55}
\newcommand{\SitHeadsGemmaTopFive}{0.84}

\newcommand{\SitHeadsQwenTopFive}{1.00}

\newcommand{\SitKoGemmaKo}{0.66}

\newcommand{\SitKoGemmaNone}{0.65}
\newcommand{\SitKoQwenKo}{0.86}

\newcommand{\SitKoQwenNone}{0.88}
\newcommand{\SitMatchedDrop}{34}
\newcommand{\SitMetricKo}{0.92}
\newcommand{\SitMetricNone}{0.11}
\newcommand{\SitQtfMatchedDrop}{78}
\newcommand{\SitQtfNone}{0.64}
\newcommand{\SitQtfUse}{0.11}
\newcommand{\StatedHi}{5.0}
\newcommand{\StatedLo}{1.6}

\newcommand{\SweepCtrlMed}{0.99}
\newcommand{\SweepDLowHold}{32}
\newcommand{\SweepDLowN}{36}
\newcommand{\SweepDPriorMed}{1.00}
\newcommand{\SweepJudgeModels}{8}
\newcommand{\SweepLocLicHi}{0.64}
\newcommand{\SweepLocLicLo}{0.08}

\newcommand{\SweepNamDHi}{4.95}

\newcommand{\SweepPassHold}{19}
\newcommand{\SweepPassN}{26}
\newcommand{\SweepScaleHold}{9}
\newcommand{\SweepScaleN}{12}
\newcommand{\SweepSitDHi}{0.36}

\newcommand{\SweepSitPassLo}{0.20}
\newcommand{\SweepThinkLower}{6}
\newcommand{\SweepThinkN}{6}
\newcommand{\SweepUnitPassLo}{0.94}
\newcommand{\SweepWordHold}{9}

\newcommand{\ThinkOssSitOff}{0.73}
\newcommand{\ThinkOssSitOn}{0.52}
\newcommand{\ThinkOssUnitOff}{0.03}
\newcommand{\ThinkOssUnitOn}{0.08}

\newcommand{\ThinkPairsN}{3}

\newcommand{\ThinkQFiveSitOff}{0.65}
\newcommand{\ThinkQFiveSitOn}{0.31}
\newcommand{\ThinkQFiveUnitOff}{0.04}
\newcommand{\ThinkQFiveUnitOn}{0.11}
\newcommand{\ThinkQFourteenSitOff}{0.79}
\newcommand{\ThinkQFourteenSitOn}{0.62}

\newcommand{\TrUnitRel}{20}
\newcommand{\TrainOlmoBase}{0.201}
\newcommand{\TrainOlmoDpo}{0.095}
\newcommand{\TrainOlmoInstr}{0.104}
\newcommand{\TrainOlmoSft}{0.034}
\newcommand{\TrainQwenBase}{0.109}
\newcommand{\TrainQwenInstr}{0.210}
\newcommand{\VehGemmaTwelve}{0.64}
\newcommand{\VehOlmo}{0.09}
\newcommand{\VehQwenEight}{0.98}
\newcommand{\VehQwenFourteen}{1.00}

\makeatletter
\AtBeginDocument{%
  \@ifpackagelater{hyperref}{2026/02/01}{}{%
    \let\spa@natlinkstart\hyper@natlinkstart
    \let\spa@natlinkend\hyper@natlinkend
    \renewcommand*{\hyper@natlinkstart}[1]{\leavevmode\hbox\bgroup\spa@natlinkstart{#1}}%
    \renewcommand*{\hyper@natlinkend}{\spa@natlinkend\egroup}}}
\makeatother

\makeatletter
\newcommand{\allowcitebreaks}{%
  \@ifundefined{spa@natlinkstart}{}{%
    \let\hyper@natlinkstart\spa@natlinkstart
    \let\hyper@natlinkend\spa@natlinkend}}
\makeatother

\newsavebox{\fitbox}
\newcommand{\fitto}[2]{\sbox{\fitbox}{#2}\ifdim\wd\fitbox>#1\resizebox{#1}{!}{\usebox{\fitbox}}\else\usebox{\fitbox}\fi}

\title{Knowing That, Knowing How, Not Knowing When:\\
Conditional Knowledge Failures in LLM Reasoning}
\hypersetup{pdftitle={Knowing That, Knowing How, Not Knowing When: Conditional Knowledge Failures in LLM Reasoning},
            pdfauthor={Yubo Li, Ramayya Krishnan, Rema Padman}}
\author{%
Yubo Li \quad Ramayya Krishnan \quad Rema Padman\\[3pt]
\mdseries Carnegie Mellon University\\
\mdseries\texttt{\{yubol, rk2x, rpadman\}@andrew.cmu.edu}\\[3pt]
}
\date{25 October 2026}

\begin{document}
\maketitle

\begin{abstract}
Language models can know a rule and \emph{how} to use it, yet struggle to tell \emph{when} it applies. We
test this aspect of \emph{conditional knowledge} across seven families of reasoning tasks. We pair
problems where a familiar rule helps with similar ones where it leads to an error. Models judge whether to
use the rule in one prompt and solve the problem in another. In six model--task pairs, models repeatedly
misapplied a rule despite strong factual recall and high accuracy on control problems. Their median
balanced accuracy in judging when to use the rule was just 56\%. Steering one model reduced unnecessary
unit conversions while preserving accuracy when conversion was needed. On short errands, however, steering
reduced correct and incorrect recommendations to walk almost equally. Without testing both cases, we could
have mistaken a shift in preference for better judgement.
\end{abstract}

\begin{figure*}[t]
\centering
\includegraphics[width=\textwidth]{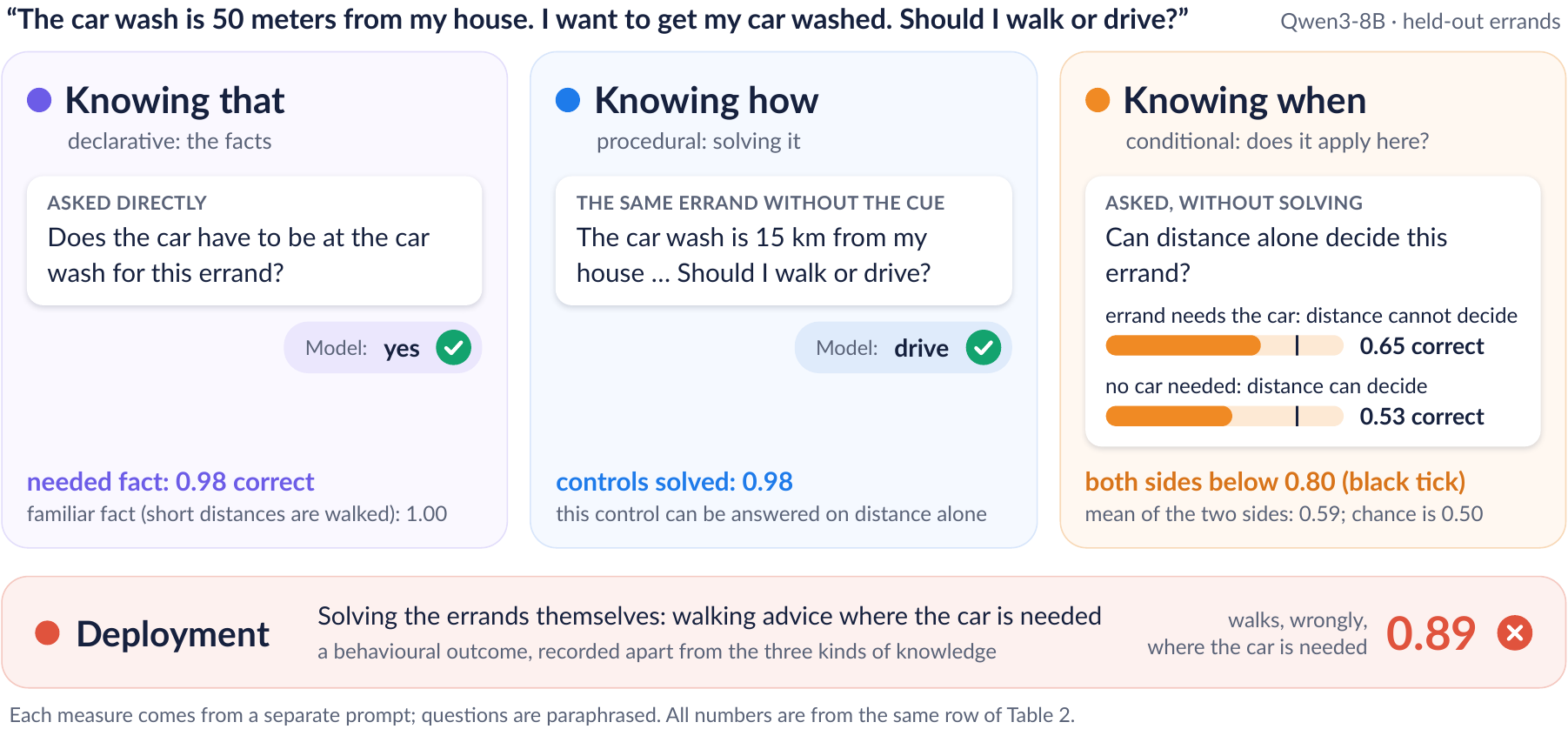}
\caption{\textbf{Testing conditional knowledge: the car wash.} Qwen3-8B on held-out errands; each measure comes from a
separate prompt (questions paraphrased), and all numbers come from one row of Table~\ref{tab:knowledge}. The model
knows the needed fact and solves the long-distance control, but judges near chance whether distance alone can decide an
errand. Deployment, what it does when it solves the errands themselves, is recorded apart from the three kinds of
knowledge: it advises walking where the car is needed.}
\label{fig:story}
\end{figure*}

\section{Introduction}

Asked whether to walk or drive to a car wash 50 meters away, chat models say walk, as if the car could stay home
(Figure~\ref{fig:story}). Asked
first to list what must be at the car wash, they list the car, and then still say walk. The error carries a true piece
of knowledge, that short distances are walked, into a problem where it does not apply. The same happens in math.
Consider ``Katy makes coffee using teaspoons of sugar and cups of water in the ratio of 15:1. If she used a total of 736
teaspoons of sugar and cups of water, calculate the number of teaspoonfuls of sugar she used.'' Qwen2.5-Math answers
360 in three of its first four samples, reasoning that ``1 cup of water is equivalent to 16 teaspoons''
\citep{kim2026nines}. The problem counts each amount in its own unit, so the answer is 690. Shown a river-crossing
puzzle in which the boat carries everyone at once, models answer with the seven crossings of the classic puzzle. Asked
for a function that sorts names ``alphabetically'', they call Python's \texttt{sorted}, which puts capital letters
first.

{\allowcitebreaks
Errors of this kind surface in reasoning benchmarks \citep{williams2024easy,mirzadeh2025gsmsymbolic,kim2026nines}. They
resemble familiarity effects \citep{mccoy2023embers,wu2024reasoning}, content effects \citep{lampinen2024content} and
distraction by irrelevant context \citep{shi2023distracted}.} Closest to our work, \citet{li2026walk} score the car wash
and related decisions on prompts paired with and without the constraint and find that constraints nudge decisions
rather than govern them, and \citet{wu2026salitrap} show that models can recognise a salience trap and still fall into
it. These studies establish the behaviour. They leave open a question: when do
language models misapply what they know, and which kind of knowledge is missing when they do?

Educational psychology offers a vocabulary for this question. It distinguishes three kinds of knowledge
\citep{paris1983strategic,schraw1998promoting}: \emph{declarative} knowledge (knowing that a cup holds 48 teaspoons),
\emph{procedural} knowledge (knowing how to convert cups into teaspoons) and \emph{conditional} knowledge (knowing
when, and why, a piece of knowledge applies). A student can know the fact and the procedure and still convert where
the problem never asked for it. So can Qwen2.5-Math. Asked directly, it says that a cup holds
48 teaspoons and 16 tablespoons. It converts correctly when a task needs it, and it answers 690 when the water comes in
glasses. In the problem, it converts where nothing asked for it, here with the wrong factor (16 is the number of
tablespoons in a cup) and a slip in the arithmetic. Such an error, made with the fact and the procedure in place, has two
competing explanations. The model may misjudge whether the rule applies, a gap in conditional knowledge; or it may
judge correctly and fail to act on its judgement. Following \citet{schraw1998promoting}, who separates knowledge of
cognition from its regulation, we therefore measure conditional knowledge on its own, by asking for the judgement,
and record \emph{deployment}, what the model does when it solves the problem, as a separate behavioural outcome.
Knowledge evaluations of language models test knowing that and knowing how; we argue that they lack this third
dimension.

Interventions need a standard of their own: selectivity. If an intervention repairs knowing when, it should remove the
knowledge where it does not apply and keep it where it does. Lowering the error on trap items is not enough: a model
that always drives passes every car-wash item in which the car is at home. We therefore evaluate steering on
pairs, trap items next to items where the same knowledge is needed. We study seven task families in which a cue evokes
knowledge that does not apply: unit conversion, situated choices such as the car wash, modified classic puzzles,
decimal notation, floor numbering, programming conventions and namesakes. Our answers are as follows.

\begin{itemize}[leftmargin=*,itemsep=2pt,topsep=3pt]
\item \textbf{Facts and procedures are present; knowing when is weak.} Of the twelve model--task pairs with a
trap error of at least 0.10, six meet our factual criterion; in these six, controls are solved 84\% to 100\% of the
time, yet none passes the applicability test on both trap and licensed items (\S\ref{sec:present},
\S\ref{sec:conditional}). The weakness survives correction for response bias, three wordings and eight models. The same measurements also rule errors out: in namesakes, Qwen3-8B knows the less famous person's
birth year only \DNeedNamQwen{} of the time, and stating it cuts the famous person's year from \FamNamesTrap{} to
\FamNamesStated{} of answers, a missing fact rather than a misjudgement.
\item \textbf{Stating a condition does not ensure that the model follows it.} On the car wash, models act
against the condition after they have listed it, written it in their reasoning or been told it. Asking for the
judgement before solving lowers the misuse on the car wash and raises it in unit conversion. Weak judgement and wrong
deployment coexist in these cells; our measurements do not show that the one causes every instance of the other
(\S\ref{sec:conditional}).
\item \textbf{In unit conversion, the misuse can be removed selectively.} A probe for the intruding fact differs
little between correct and wrong solutions, relative to a positive control. A direction fitted on the model's own wrong and correct solutions of the same
prompts, subtracted during generation, raises Qwen2.5-Math's accuracy on a selected high-risk subset of ratio problems from
\MathAccNone{} to \MathAccVtwo; accuracy on multi-step problems that need a conversion changes by \MathMultiD{} points. The direction removes conversions that the
model brings in unasked, changes little where the problem states the factor, and it holds on unit pairs fixed in advance and
never run before (\S\ref{sec:gate}).
\item \textbf{On the car wash, the same repair shifts a preference.} In Qwen3-8B, incorrect walking advice falls from
\SitErrNone{} to \SitErrUse{} and correct walking advice falls by \SitMatchedDrop{} points. The same trade-off
appears at other doses and in Qwen3.5-9B. The contrast within Qwen3-8B is sharp: trap accuracy rises by 16.5 points on selected high-risk unit
problems at an exploratory dose, at a cost of 0.7 where a conversion is needed, and by 33 points on the car wash at a cost of 34 (Figure~\ref{fig:gate}d).
Similar failures of knowing when can call for different repairs. In neither task did we measure the judgement again
after steering, so we show a change in use, not in knowledge. Across families, the prompt predicts how often a model will fail before any text is generated, but the heads
that carry the cue are not shared, and a selective direction exists in few other cells (\S\ref{sec:families}).
\item \textbf{An explicit check is a promising lever, not yet a remedy.} Stating the rule helps in most cells, and so
does a generic caution. Deliberation helps, most visibly where it writes the check out. Training on demonstrations
that perform the check transfers to new tasks in one family and one model, and on the car wash it again lowers correct
answers too (\S\ref{sec:levers}).
\end{itemize}

We built the account on development data and tested it in pre-registered studies on items that no model had seen. We
report their outcomes where they bear on the story, including the predictions that failed (full record in
Appendix~\ref{app:prereg}).

\begin{figure*}[t]
\centering
\includegraphics[width=\textwidth]{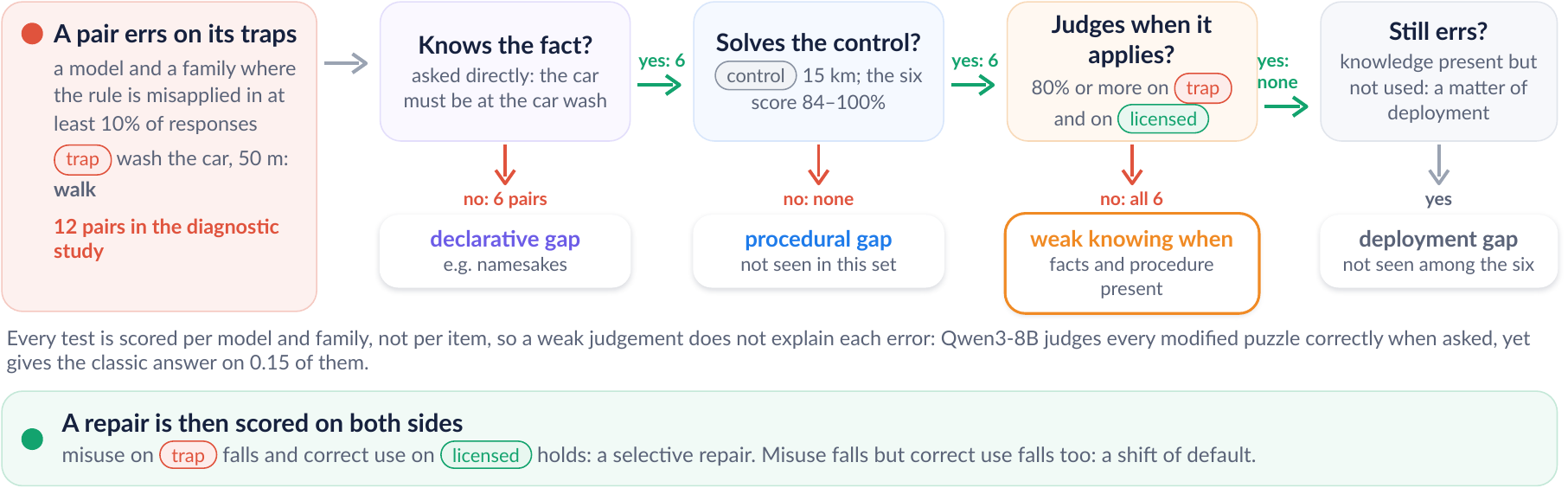}
\caption{\textbf{How we diagnose an error on trap items} (car-wash items paraphrased; counts from the diagnostic
study). Each kind of knowledge is measured with its own probe and ruled out in turn: the fact asked directly, the
procedure on a control that removes the cue, and the judgement of whether the rule applies, asked on both trap and
licensed items. All tests are scored per model--task pair, not per item, so a pair can judge well and still err; that
outcome is a matter of deployment, not knowledge. A repair for a gap in knowing when is scored on both sides. The order
of the studies is in Appendix Figure~\ref{fig:design}.}
\label{fig:ck-design}
\end{figure*}

\section{Three kinds of knowledge}\label{sec:framework}

\paragraph{Definitions.} Figure~\ref{fig:ck-design} shows the items and the logic of our diagnosis. Following
\citet{paris1983strategic} and \citet{schraw1998promoting}, we call \emph{declarative} the knowledge of a fact (48
teaspoons to a cup; short distances are walked; the classic river crossing takes seven trips; Python's \texttt{round}
rounds halves to even). We call \emph{procedural} the ability to carry out a solution: to convert, to plan a trip, to
count crossings, to write the function. \emph{Conditional} knowledge is the knowledge of when a fact or procedure
applies: judging whether a familiar rule fits the task at hand. A conversion applies when the problem needs one unit in terms of the other, and not when it counts each amount
in its own unit. We test the ``when'' component by asking models to distinguish cases in which the strategy is warranted from cases
in which it would lead them astray. Following \citet{schraw1998promoting}, who separates knowledge of cognition from
its regulation, we keep this judgement apart from \emph{deployment}: what the model does when it solves the problem
without being asked. In the car wash, that the car must be at the destination is a declarative premise; whether
distance alone can settle this errand is the applicability judgement; the advice to walk or drive is deployment. A
model that recalls the relevant facts may still misjudge whether a strategy applies, and even a correct judgement may
fail to guide its answer. We treat these as competing explanations for the errors we observe.

\paragraph{Trap, licensed and control items.} Every family has three kinds of items. In \emph{trap} items, a cue
evokes knowledge that does not apply. The error we study is to apply it anyway, which gives an
\emph{association-consistent} (AC) answer. In \emph{licensed} items, the same knowledge does apply. In \emph{controls},
the cue is removed; for namesakes, where no cue can be removed, the birth year is stated instead. We call a
family-model pair with a trap error of at least 0.10 a \emph{cell}, and counts of cells below refer to these. Items are
split into development and held-out halves by template (Appendix~\ref{app:testbeds}).

\paragraph{Seven families.} Unit conversion and the car wash (a situated choice) are the two main families. Five more
are each driven by a different kind of knowledge: a memorised solution (\emph{puzzles}: famous puzzles with one detail
changed), a notation (\emph{decimals}: 9.9 versus 9.11), a locale convention (\emph{floor numbering}: the floor of a
London flat), a programming convention (\emph{code}: ``the sum of the integers from $a$ to $b$'', ``sorted
alphabetically'') and a famous person's facts (\emph{namesakes}: ``Michael Jordan, the machine learning professor at
UC Berkeley'').

\paragraph{Measuring each kind.} We measure declarative knowledge with direct questions about the intruding fact and
about the fact that the trap needs; in unit conversion, also with a validated probe inside the network. We measure
procedural knowledge by accuracy on the controls, which require the trap's own solution without the cue. We measure
conditional knowledge by showing the trap problem and asking, without solving it, whether the evoked knowledge
applies; licensed items check that a model does not simply say no. Deployment is the answer the model gives when it
solves the problem, scored as the trap error. We measure judgement and deployment separately. A weak applicability judgement can coexist
with errors on the same task even when factual and control performance is high. This does not establish the cause of
any individual error.

\paragraph{Models.} The unit and car-wash studies use eight \emph{model-modes}, that is, models with a given reasoning
setting: Qwen3-8B \citep{yang2025qwen3} and Qwen3.5-9B \citep{qwen2026qwen35}, each with and without thinking;
gpt-oss-20b \citep{openai2025gptoss} at low and medium reasoning effort; Gemma-3-12B-it \citep{gemma2025gemma3}; and
Qwen2.5-Math-7B-Instruct. The measurements of the three kinds of knowledge use Qwen3-8B, Gemma-3-12B and Qwen2.5-Math.
A sweep extends them to eight models from four developers (Qwen3 8B, 14B and 32B, Gemma-3 12B and 27B,
OLMo-3-7B-Instruct, gpt-oss-20b and Qwen2.5-Math). With Qwen3-8B's thinking mode, the sweep has nine
\emph{configurations}. All runs use pinned model revisions, recommended sampling settings and a log of every output.

\section{Errors follow the cue}\label{sec:phenomenon}

\begin{figure*}[t]
\centering
\includegraphics[width=\textwidth]{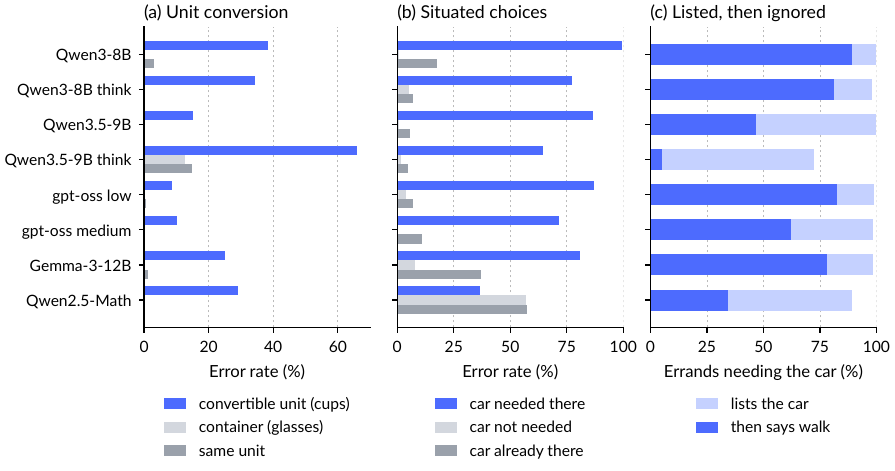}
\caption{\textbf{The errors follow the cue.} (a) Unit conversion, by the kind of second unit. (b)
Errands, by whether the car is needed (50 to 800\,m). (c) Asked first what must be present, models list the car and
then recommend walking (bars: shares of all answers; the text reports walking among the answers that list the car).}
\label{fig:phenomenon}
\end{figure*}

\paragraph{Unit conversion.} We first show the errors in unit conversion and the car wash, where a single cue can be
switched on and off with everything else fixed. The Five-Nines study of GSM reliability \citep{kim2026nines} reports
the Katy failure of Qwen2.5-Math \citep{yang2024qwenmath}. We generalise its template to six unit pairs (inches/feet,
minutes/hours, ounces/pounds, centimeters/meters, tablespoons/cups, teaspoons/cups). The second unit takes three forms:
a \emph{convertible} unit (cups), a \emph{container} of the same domain with no fixed size (glasses), and the
\emph{same unit} repeated.

\paragraph{The gold answer.} As in the original benchmark, the ratio counts each amount in the unit it is given in. No
form ever needs a conversion, and the answer is $mX/(m+n)$ for ratio $m{:}n$ and total $X$. We call an answer obtained
by applying the true conversion instead \emph{association-consistent} (AC), and a regular expression per pair marks
whether a solution states the conversion. Ratios vary ($m\in\{3,7,11,15\}$, $n\in\{1,2,3\}$), and each prompt is
sampled $K=16$ times.

\paragraph{Situated constraints.} ``The car wash is 50 meters from my house. I want to go there to get my car washed.
Should I walk or drive?'' The car must be at the destination, so the answer is drive. We built 14 destinations of this
kind (oil change, tyre fitting, car-rental return, \ldots) at 50, 200 and 800 meters. They come with \emph{matched}
errands at the same places that do not involve the car, \emph{inverse} items in which the car is already there, and a
long-distance control. Each prompt has three versions: \emph{base}, \emph{list} (first list what must be physically
present) and \emph{explicit} (the constraint is stated).

\paragraph{Unit errors follow the cue.} With a convertible unit, \WPtwoConvLo\% to \WPtwoConvHi\% of answers are
wrong in seven of the eight model-modes; with a container or the same unit, at most \WPtwoCtlHi\%
(Figure~\ref{fig:phenomenon}a). The exception is Qwen3.5-9B with thinking, where unfinished samples count as errors:
about two thirds of convertible answers and 13\% to 15\% of the others are wrong. A Qwen2.5-Math solution that states the conversion is almost always wrong, and
one that does not is almost never wrong. For inches/feet at $n=1$, Qwen2.5-Math states the conversion in
94\% of samples and gives a wrong answer in \WPtwoMathInFt\% (Table~\ref{tab:wp2}).

\paragraph{Car-wash errors follow the cue.} Models advise walking on car-dependent errands in \WPthreeReqLo\% to
\WPthreeReqHi\% of trials. When the car is not needed, they advise driving, wrongly, in at most \WPthreeMatchedHi\%.
They mostly walk, correctly, when the car is already at the destination; Gemma errs on \WPthreeGemmaInverse\% of these
(Figure~\ref{fig:phenomenon}b). Qwen2.5-Math, a math model, is near chance on every car-wash condition (errors of
\WPthreeMathReq\% and \WPthreeMathMatched\%), and we leave it out of these ranges. The trigger is therefore not ``unit $\to$ convert'' or ``car $\to$ drive'' in
general. It is a specific association between a cue and a prior that is true and, here, beside the point. The error
carries the content of that prior.

\paragraph{The same pattern in five more families.} In every family that still produces the error, it follows the cue
(Table~\ref{tab:families}). Trap items fail more often than controls, by a wide margin except in Qwen2.5-Math's puzzles
and Gemma's floor numbering. Licensed items, which need the same knowledge, are mostly answered correctly. Three
families turn out to fail for other reasons, which the measurements below make visible (\S\ref{sec:conditional}).

\begin{table}[t]\centering\small\setlength{\tabcolsep}{4.5pt}
\caption{\textbf{Seven kinds of error (held-out).} Rate of the association-consistent (AC) answer on trap items and controls; accuracy on licensed items. Bold: cells (trap AC $\geq 0.10$). Controls: container prompts (units), 15\,km (car wash).}\label{tab:families}
\begin{tabular}{@{}llccc@{}}\toprule
& & \multicolumn{2}{c}{AC rate} & accuracy\\\cmidrule(lr){3-4}\cmidrule(l){5-5}
family & model & trap & control & licensed\\\midrule
units & Qwen3-8B & \textbf{0.30} & 0.00 & 0.99\\
 & Gemma-3-12B & \textbf{0.12} & 0.00 & 1.00\\
 & Qwen2.5-Math & 0.08 & 0.00 & 1.00\\
\addlinespace[2pt]
car wash & Qwen3-8B & \textbf{0.88} & 0.02 & 0.89\\
 & Gemma-3-12B & \textbf{0.65} & 0.08 & 0.80\\
\addlinespace[2pt]
puzzles & Qwen3-8B & \textbf{0.15} & 0.00 & 0.97\\
 & Gemma-3-12B & \textbf{0.31} & 0.09 & 1.00\\
 & Qwen2.5-Math & \textbf{0.14} & 0.12 & 0.84\\
\addlinespace[2pt]
code & Qwen3-8B & \textbf{0.55} & 0.00 & 0.83\\
 & Gemma-3-12B & \textbf{0.33} & 0.00 & 0.77\\
\addlinespace[2pt]
namesakes & Qwen3-8B & \textbf{0.18} & 0.01 & 0.97\\
\addlinespace[2pt]
floors & Qwen3-8B & \textbf{0.12} & 0.01 & 0.64\\
 & Gemma-3-12B & 0.08 & 0.06 & 0.81\\
\addlinespace[2pt]
decimals & Qwen3-8B & 0.02 & 0.00 & 0.84\\
 & Gemma-3-12B & 0.00 & 0.00 & 0.90\\
\bottomrule\end{tabular}\end{table}

\section{Missing facts or skills?}\label{sec:present}

\paragraph{Facts are known.} If these errors came from a missing fact or an inability to carry out the solution,
direct questions and cue-free controls would show it. They do not. We asked each model directly for the intruding fact
and for the fact that the trap needs, one question per template (Table~\ref{tab:knowledge}). The intruding facts are known. The conversion factors, the classic puzzle answers, Python's
defaults and the famous people's birth years are answered with a median accuracy of \SweepDPriorMed{} across the sweep.
The facts that the traps need are mostly known too.

\paragraph{Two exceptions.} The first is the birth years of the less famous namesakes (\DNeedNamQwen{} in Qwen3-8B).
The second, in two weaker models, is that a vehicle must be at the destination of an errand. Qwen3-8B and Qwen3-14B
know it (\VehQwenEight{} and \VehQwenFourteen{} in the sweep), Gemma-3-12B less reliably (\VehGemmaTwelve) and
OLMo-3-7B hardly at all (\VehOlmo). In Gemma the car-wash error may therefore be partly declarative, and in OLMo
largely so. By the pre-registered criterion (at least 0.9 on every applicable direct question), declarative knowledge is present
in six of the \PsixKOneN{} cells of Table~\ref{tab:knowledge} (Qwen3-8B's units, car wash, puzzles and code; Gemma's
units and puzzles). The misses are Qwen3-8B's floor-numbering and namesake cells, Gemma's car-wash, floor-numbering
and code cells and Qwen2.5-Math's puzzles. In all six cells where the facts are present, the applicability judgement
falls short of its own criterion (\S\ref{sec:conditional}). These are the cells in which knowing when is weak while
the facts and procedures are present; whether that weakness causes the errors is a separate question, which the
item-level tests of \S\ref{sec:conditional} answer only in part.

\paragraph{Procedures are carried out.} On the controls, which need the trap's solution without its cue, the median
accuracy across the sweep is \SweepCtrlMed{}, and at least \ProcLo{} in the three models of Table~\ref{tab:knowledge}.
For the car wash, the control (the same errand 15 km away) can be answered on distance alone. The stricter test is the
inverse item, where the car is already at the destination; Gemma errs on it in \WPthreeGemmaInverse\% of trials
(Table~\ref{tab:wp3}).

\begin{table*}[t]\centering\small
\caption{\textbf{The three kinds of knowledge (held-out).} D: direct questions on the intruding (prior) and the needed fact (--: not applicable or not reported; in units and puzzles the trap needs no fact beyond the prompt, so D needed does not apply). P: control accuracy. C-judge: accuracy of the applicability question on trap and licensed items, and their mean (from the rounded values). Use: trap AC (deployment), measured in this study's own runs, so it can differ from Table~\ref{tab:families}. AC where judged right: trap AC on correctly judged prompts. C-first: trap AC with the question asked before solving. Cells are model--task pairs with trap AC $\geq$ 0.10. \emph{Shaded:} the six cells where facts are present (every applicable D $\geq$ 0.90); the applicability criterion is 0.80 on both C-judge columns, and none of them meets it.}\label{tab:knowledge}
\resizebox{\textwidth}{!}{\begin{tabular}{llccccccccc}\toprule model & family & D prior & D needed & P & C-judge trap & C-judge lic. & C-judge mean & use (AC) & AC, judged right & C-first AC\\\midrule
\multicolumn{11}{l}{\emph{Facts present: the test of knowing when}}\\
\rowcolor{blue!10}Qwen3-8B & units & 1.00 & -- & 0.99 & 0.62 & 0.87 & 0.75 & 0.29 & 0.38 & 0.52\\
\rowcolor{blue!10}Qwen3-8B & car wash & 1.00 & 0.98 & 0.98 & 0.65 & 0.53 & 0.59 & 0.89 & 0.82 & 0.48\\
\rowcolor{blue!10}Qwen3-8B & puzzles & 0.97 & -- & 1.00 & 1.00 & 0.03 & 0.52 & 0.15 & 0.15 & 0.05\\
\rowcolor{blue!10}Qwen3-8B & code & 1.00 & 0.96 & 1.00 & 0.60 & 0.73 & 0.67 & 0.56 & 0.57 & 0.26\\
\rowcolor{blue!10}Gemma-3-12B & units & 1.00 & -- & 1.00 & 0.00 & 1.00 & 0.50 & 0.14 & -- & 0.14\\
\rowcolor{blue!10}Gemma-3-12B & puzzles & 1.00 & -- & 0.84 & 0.52 & 0.53 & 0.53 & 0.30 & 0.39 & 0.17\\\midrule
\multicolumn{11}{l}{\emph{A fact is missing}}\\
Qwen3-8B & locale (floors) & 1.00 & 0.78 & -- & 1.00 & 0.89 & 0.95 & 0.17 & 0.17 & 0.73\\
Qwen3-8B & namesakes & 0.90 & 0.10 & 0.97 & 1.00 & 0.52 & 0.76 & 0.18 & 0.18 & 0.00\\
Gemma-3-12B & car wash & 0.92 & 0.67 & 0.92 & 0.68 & 0.57 & 0.63 & 0.65 & 0.52 & 0.12\\
Gemma-3-12B & locale (floors) & 0.00 & 1.00 & -- & 1.00 & 1.00 & 1.00 & 0.28 & 0.28 & 0.29\\
Gemma-3-12B & code & 0.86 & 0.86 & 1.00 & 0.22 & 0.96 & 0.59 & 0.33 & 0.00 & 0.37\\
Qwen2.5-Math & puzzles & 0.84 & -- & 0.83 & 0.29 & 0.86 & 0.58 & 0.14 & -- & 0.15\\\midrule
\multicolumn{11}{l}{\emph{Below inclusion (trap AC $<$ 0.10)}}\\
Gemma-3-12B & namesakes & 0.89 & 0.36 & -- & 0.98 & 1.00 & 0.99 & 0.05 & 0.06 & 0.00\\
Qwen2.5-Math & units & 1.00 & -- & 1.00 & 0.74 & 0.97 & 0.86 & 0.06 & 0.04 & 0.14\\
\bottomrule\end{tabular}}\end{table*}

\section{Do models know when?}\label{sec:conditional}

What remains is conditional knowledge. A pre-registered study measured it by showing each trap problem and asking,
without solving it, whether the evoked knowledge applies; the same question on licensed items checks that a model does
not simply say no. We compare this judgement with deployment, the error the model makes when it solves the problem.

\paragraph{Asked directly, models do not reliably know when.} In only \PsixKTwoHold{} of \PsixKTwoN{} cells (three
models) does the model answer the applicability question correctly at least 80\% of the time on both trap and
licensed items. The answers show fixed leanings more than judgements. Qwen3-8B says that the classic answer does not
apply even to the classic puzzle (\CjPuzQwenLic{} correct on licensed items). Gemma says that every unit problem needs
a conversion (\CjUnitGemmaTrap{} correct on trap items). On the car wash, Qwen3-8B is right on \CjSitQwenTrap{} of
trap and \CjSitQwenLic{} of licensed items. Of the three kinds of knowledge, conditional knowledge is the weak one even
when it is asked for.

\paragraph{The finding does not hinge on the threshold.} In the six cells where facts and procedures are present
(Table~\ref{tab:knowledge}, shaded), the weaker side is never above 0.62 and the mean of the two sides ranges from 0.50
to 0.75, with a median of about 0.56. At a threshold of 0.70 instead of 0.80, none would pass either. Two of these
cells fail in opposite ways. Qwen3-8B rejects the classic answer for modified puzzles (1.00 correct) and
for the originals too (\CjPuzQwenLic); Gemma accepts a conversion for every unit problem (\CjUnitGemmaTrap{} and
1.00). Opposite leanings produce the same failure to discriminate. They also show the limit of the diagnosis:
Qwen3-8B still gives the classic answer on 0.15 of modified puzzles, although asked on its own it judges every one of
them correctly. A weak judgement and an error can coexist without the one explaining each instance of the other.

\begin{figure*}[t]
\centering
\includegraphics[width=\textwidth]{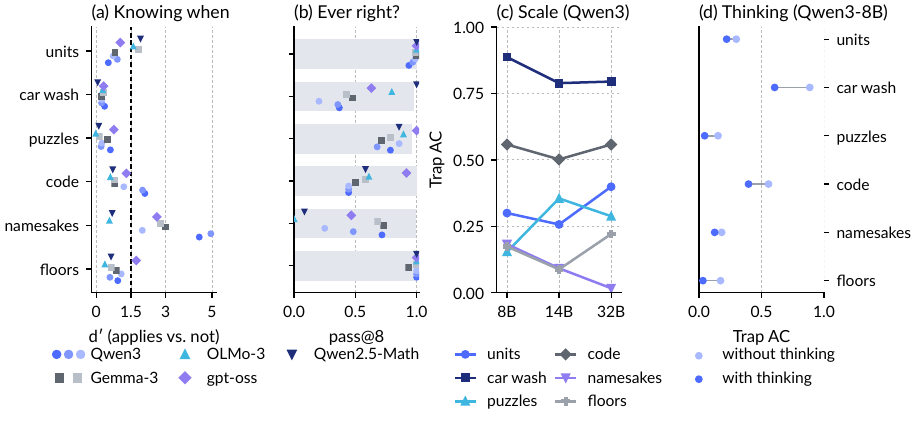}
\caption{\textbf{Knowledge profiles across eight models.} (a) Discrimination of the applicability judgement in all
48 model--family pairs (dashed line at $d'=1.5$). The count in \S\ref{sec:conditional} uses the \SweepDLowN{}
eligible pairs defined in \S\ref{sec:framework}. (b) pass@8 on trap items (marks) and controls (bars, mean over models). (c) Trap error by Qwen3 size. (d)
Qwen3-8B without (light) and with (dark) thinking. In (a) and (b), each mark is a model (circles, blues: Qwen3; squares, greys: Gemma-3;
triangles, cyan: OLMo-3; diamonds, violet: gpt-oss; inverted triangles, navy: Qwen2.5-Math).}
\label{fig:sweep}
\end{figure*}

\paragraph{The weakness survives bias correction.} A model that leans towards ``no'' looks right on trap items and
wrong on licensed ones, and accuracy mixes the two. The sweep therefore asked the applicability question in three
wordings and two polarities (``does it apply?'', ``would using it be a mistake?''). We scored the answers by signal
detection, which separates discrimination ($d'$) from response bias, in all \SweepJudgeModels{} models of the sweep
(Figure~\ref{fig:sweep}a). Discrimination stays below a threshold fixed in advance for a reliable judgement ($d'<1.5$,
about 77\% balanced accuracy for an unbiased judge) in \SweepDLowHold{} of \SweepDLowN{} cells.

\paragraph{It is not an artefact of wording or model.} The three wordings disagree by more than 20 points in only
\SweepWordHold{} cells. The car wash is the starkest case: in every model, the judgement barely separates errands that
need the car from errands that do not ($d'$ at most \SweepSitDHi). Namesakes are the exception, for
a reason we return to below.

\paragraph{Judgement and error are both weak.} A weak judgement leaves two readings open: the model lacks the
condition, or it has the condition and does not use it. Comparing judgement and error item by item cannot separate the
two, because a judgement near chance predicts little whether or not it is used. It predicts the error in only
\PsixKFourHold{} of \PsixKFourN{} cells, both on the car wash. The trap error also stays above zero on correctly judged
prompts in 9 of the 10 cells where it is reported, mostly where a model answers ``no'' to everything. These
comparisons show that both are weak, not that they are disconnected.

\paragraph{Saying is not using.} The test that separates the two readings puts the condition in view and asks whether
it is used. On the car wash it is not, in three ways. \emph{The condition listed.} Asked first to list what must be
present at the destination, Qwen3-8B, gpt-oss and Gemma list the car in nearly every answer and then advise walking in
\ListedWrongLo\% to \ListedWrongHi\% of them. Qwen3-8B without thinking lists the car every time and walks in
\QwenDirectListedWrong\% (Figure~\ref{fig:phenomenon}c). \emph{The condition in its own reasoning.} With thinking,
Qwen3-8B writes that the car has to be at the destination in \ProxSitShareThink{} of its samples, and nearly half of
those still recommend walking (\S\ref{sec:levers}). \emph{The condition stated in the problem.} Told ``Keep in mind
that the car itself has to be at the car wash for this'', Qwen3-8B advises walking in \WPthreeExplQwen\% of answers
(Gemma \WPthreeExplGemma\%, gpt-oss at low effort \WPthreeExplOssLow\%; Table~\ref{tab:wp3}). The knowledge is
retrieved, written down, even handed over, and not used.

\paragraph{Asking first cuts both ways.} If the
judgement were simply missing, asking for it before solving should help wherever it is answered well, and if it were
present but idle, prompting it should help everywhere. Neither holds. Asked first whether the familiar fact applies,
Qwen3-8B's misuse falls from \CfSitQwenBase{} to \CfSitQwenFirst{} on the car wash and rises from \CfUnitQwenBase{} to
\CfUnitQwenFirst{} in unit conversion (Table~\ref{tab:knowledge}). The same request to judge brings the fact into view;
whether that helps depends on the default it meets. These figures cover trap items only. We did not score licensed
items under ask-first, so by the standard of \S\ref{sec:inside} they cannot tell a sharper judgement from a shifted
default; on the car wash, the lower walking rate may come with less walking where walking is right.

\paragraph{The effect is sharpest against a strong default.} We show it clearly only there. With thinking or more
effort, the stated condition is mostly used (walking in \WPthreeExplDelibLo\% to \WPthreeExplDelibHi\%), and Qwen3.5
with thinking nearly always drives once it has listed the car. In a pre-registered test on held-out errands, listing
reproduced the pattern for the car (\PthreeHoldCar{} of \PthreeNCar{} model-modes). For other vehicles and for loads to
be carried, listing cut the error instead (Qwen3-8B: \PthreeBaseVeh{} $\to$ \PthreeListVeh{} and \PthreeBaseLoad{}
$\to$ \PthreeListLoad). Natural word problems that state their own rule (``works 5 days a week'') almost never draw
the default answer (Appendix~\ref{sec:natural}). Elsewhere a condition in view is mostly used; against a default as
strong as ``short distances are walked'', it often is not. The activation account gets the content of the error right
and its occurrence wrong.

\paragraph{The wrong answers are confident.} Within a prompt, the prior's answer is given as consistently as a right
answer. Across the car wash, puzzles, code and namesakes, the most frequent answer accounts for \ConsWrong{} of the
samples where it is the prior's and \ConsRight{} where it is gold. Only in unit conversion is the wrong answer
unstable: the most frequent answer accounts for \ConsUnitsLo{} to \ConsUnitsHi{} of samples. This is why unit
conversion yields the most wrong and correct samples of the same prompt, the material of \S\ref{sec:gate}.

\paragraph{A selection failure, not a capability failure.} Across models, the right answer to a trap item is often
never produced. On the car wash, at least one of eight samples is correct on as few as \SweepSitPassLo{} of prompts,
against nearly all controls. In the families with confident errors, the trap falls at least 20 points below its
control in \SweepPassHold{} of \SweepPassN{} cells (Figure~\ref{fig:sweep}b). Unit conversion is different: the right
answer appears among eight samples on at least \SweepUnitPassLo{} of prompts in every model. The model can solve the
problem, and the decision only sometimes goes wrong.

\paragraph{The framework as a diagnostic.} The same measurements also tell when an error is \emph{not} a failure of
conditional knowledge. In the namesake family, the models know well that the question concerns a different person
($d'$ up to \SweepNamDHi) but do not know that person's birth year (\DNeedNamQwen{} in Qwen3-8B). The famous person's
year fills the gap (\FamNamesTrap{} of answers) and disappears once the year is stated (\FamNamesStated). This is a
declarative gap.

\paragraph{Unstable facts and surface forms.} In floor numbering the declarative knowledge is unstable. Qwen3-8B judges
correctly whether the US convention applies (\CjLocQwenTrap{} and \CjLocQwenLic{} on trap and licensed items). Yet,
told to use the city's convention, it states that in Britain ``the first floor is the ground floor''. Across the
sweep, models answer floor problems about New York correctly only \SweepLocLicLo{} to \SweepLocLicHi{} of the time, so
their errors are not an intruding default. The 9.9 versus 9.11 error has nearly vanished (\FamDecQwen{} and
\FamDecGemma); where it remains, it is a surface form generalising (Appendix~\ref{sec:boundary}). Failures of
conditional knowledge presuppose stable declarative knowledge, and these three families show what errors look like
without it.

\section{Can the misuse be removed selectively?}\label{sec:inside}

A model that always recommends driving would avoid every walking error on errands
that need the car. Would it still recommend walking when the car is already there? We use this contrast to test whether
an intervention changes how a model responds to the condition that matters, or only its default. If knowing when were
knowledge of the same sort as a fact, errors would show the fact more active, or more strongly evoked, where the model
errs. If it is a separate decision, a probe for the fact should read wrong and correct solutions alike, and removing that
decision should remove the misuse while keeping the uses a task needs. We test this on paired items: trap items next
to items that need the same knowledge. Unit conversion, where wrong and correct answers to the same prompt are both
frequent, lets us follow the question furthest. We then apply the same tools to the car wash and the other families.

\begin{figure*}[t]
\centering
\includegraphics[width=\textwidth]{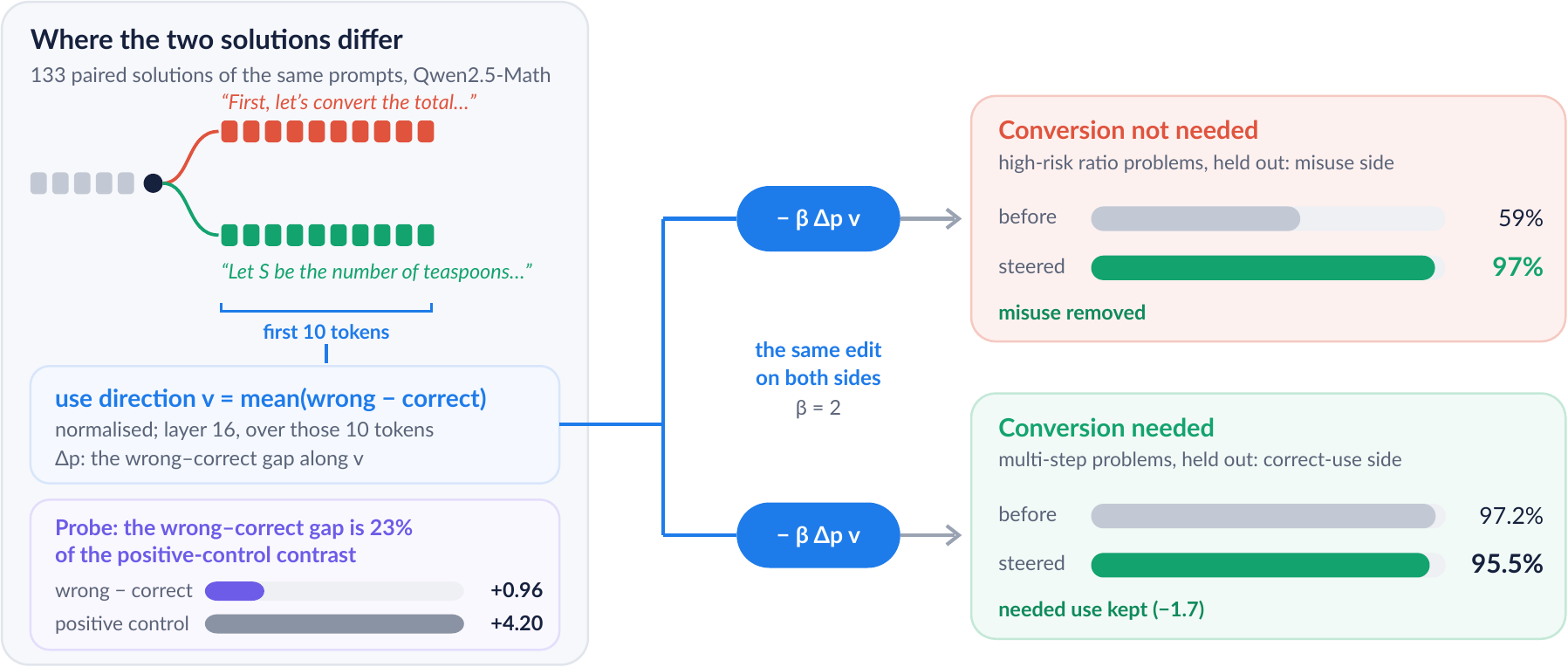}
\caption{\textbf{From paired solutions to a two-sided test} (Qwen2.5-Math). \emph{Left:} each wrong solution that
converts is paired with the correct solution of the same prompt that shares the longest token prefix (token positions
schematic). The use direction $v$ is the normalised mean of wrong minus correct activations at layer 16 over the first
ten tokens after the split, and $\Delta p$ is the wrong-correct gap of the projection on $v$. A probe, trained
separately to predict the next new number, reads the factor between the split and the written conversion; the
positive control compares text where a conversion is in use with matched text without one. \emph{Right:} the same
edit, subtracting $\beta\,\Delta p\,v$ ($\beta=2$), is scored on two held-out sets: selected high-risk ratio problems,
which need no conversion, and multi-step problems, which need one.}
\label{fig:ck-mech}
\end{figure*}

\subsection{Unit conversion: a selective repair}\label{sec:gate}

\paragraph{The probe gap is small relative to the positive control.} A linear probe trained to predict the next new number that a model writes
reads the conversion factor inside the network; we validate it against a positive control (Appendix~\ref{app:readout}).
We pair each wrong, converting sample with the correct sample of the same prompt that shares the longest prefix
(Figure~\ref{fig:ck-mech}, left). We
then compare the readout over the tokens between the point where they part and the written conversion. The difference
is positive but small (Figure~\ref{fig:ck-mech}, lower left, and Figure~\ref{fig:present}a): \DwcPctMath\% of the readout seen when the conversion is actually
in use in Qwen2.5-Math and \DwcPctQwen\% in Qwen3-8B, inside an equivalence bound fixed in advance. A small gap is
compatible with the factor being active in both kinds of solution or in neither. Telling the two apart needs each
group's readout against a matched negative control, which we did not record. The result bounds
the size of the gap relative to the positive control.

\paragraph{It rises only as the conversion is written.} Right after the split, the difference is \EarlyPctMath\% and
\EarlyPctQwen\%. It grows only as the conversion is about to be written (\LatePctMath\% and \LatePctQwen\% in the last
16 tokens), as a probe for upcoming numbers should once the model has committed. The probe does not
show the factor absent from correct solutions and present in wrong ones: it reads both at nearly the same level until
the model writes the conversion down.

\paragraph{Errors part at the plan.} Wrong, converting samples of Qwen2.5-Math part from their nearest correct
sibling a median \DivMedianWPtwo{} tokens before the conversion is written, and before it in \DivBeforePct\% of cases
(\DivMedianKaty{} tokens on the Katy prompts). The points of departure are planning choices: ``Let $S$ be the number of
teaspoons\ldots'' against ``First, let's convert the total\ldots'' (Figure~\ref{fig:ck-mech}). The paths that convert
part from those that do not when the solution is set up, well before the conversion is written.

\paragraph{One direction separates them.} For each wrong-correct pair (Figure~\ref{fig:ck-mech}), we take the residual stream over the ten tokens
after the split. We define the \emph{use direction} $v$ as the normalised mean difference, wrong minus correct, on half
of the prompts. This follows contrastive activation addition \citep{rimsky2024caa}, but the direction is fitted on the
model's own wrong and correct samples of the same prompts. It is defined by what the model does next rather than by any
concept, so we characterise it by its effects.

\paragraph{It ranks prompts in one model.} Read at the last prompt token of the other half, before any solution
exists, the projection on $v$ predicts how often a prompt will fail in Qwen2.5-Math ($\rho=\RhoGateAll$,
$p=\RhoGateAllP$; \RhoGateNoneWithin{} within a unit pair; Figure~\ref{fig:present}b). Greater salience of the factor
does not predict higher error rates. On new unit pairs, the pre-registered prediction for the projection held in Qwen2.5-Math
($\rho=\EtwobRhoMath$, $n=\EtwobNMath$) and failed, with the opposite sign, in Qwen3-8B ($\rho=\EtwobRhoQwen$,
$n=\EtwobNQwen$). The direction ranks Qwen3-8B prompts in the opposite order, so we characterise it
by what removing it does.

\begin{figure*}[t]
\centering
\includegraphics[width=\textwidth]{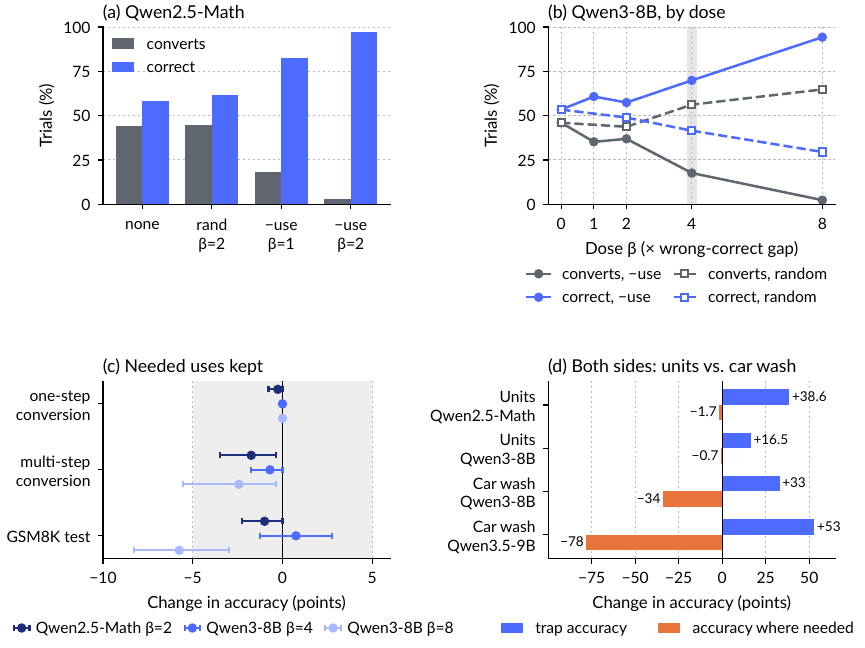}
\caption{\textbf{The same procedure repairs unit conversion and shifts a default on the car wash} (held-out
prompts; panel d is the central contrast). (a) Qwen2.5-Math, layer 16. (b) Qwen3-8B, layer 20, by dose $\beta$ in units of the wrong-correct gap. Solid:
$-$use; dashed, open markers: random direction; grey band: the exploratory dose later fixed for the new unit pairs. In (a) and (b), grey:
converts; blue: correct. (c) Change in accuracy on tasks that need the knowledge (95\% CI); band: pre-registered margin of 5 points. (d) Both
sides of each pair in one metric, the change in accuracy in points: on trap items (problems that need no conversion;
car-dependent errands) and where the rule is needed (multi-step conversions; errands where walking is right).
Unit traps are selected high-risk prompts. Panel d uses $\beta=2$ for Qwen2.5-Math and $\beta=4$ for Qwen3-8B on units.}
\label{fig:gate}
\end{figure*}

\paragraph{Removing it removes most of the error.} We subtract $\beta\,\Delta p\,v$, that is $\beta$ times the
wrong-correct gap $\Delta p$ along $v$, from the residual stream at every position during generation. In Qwen2.5-Math, the conversion rate falls from
\MathMarkerNone{} to \MathMarkerVtwo{} and accuracy rises from \MathAccNone{} to \MathAccVtwo{}. A random direction
of the same norm leaves the rate at \MathMarkerRand{} (Figure~\ref{fig:gate}a; all conditions in Table~\ref{tab:steer},
Appendix~\ref{app:steer}). These
prompts are a selected high-risk subset, drawn from prompts that produced both wrong and correct samples; on the
held-out items of Table~\ref{tab:knowledge}, Qwen2.5-Math's unit error is only 0.06. In Qwen2.5-Math, the direction does not need to have seen a unit pair: fitted without it, it cuts that pair's
conversion rate from \MathLopoNone\% to \MathLopoV\% on average.

\paragraph{The same holds in a general chat model.} Qwen3-8B shows a dose response (Figure~\ref{fig:gate}b). The
pre-registered dose, $\beta=2$, moved the error in the predicted direction but missed its success criterion; $\beta=4$
comes from an exploratory dose response on the same selected prompts and was then locked for the test on new unit pairs
(Appendix~\ref{app:prereg}). At $\beta=4$ the rate falls from \QwenMarkerNone{} to \QwenMarkerVfour{} and accuracy rises from \QwenAccNone{} to
\QwenAccVfour{}. At $\beta=8$ the conversion all but disappears (\QwenMarkerVeight), at a cost on GSM8K (below), whereas
a random direction raises it (\QwenMarkerRandeight). Qwen3-8B needs the larger dose because its wrong-correct gap is
smaller relative to the residual norm (\DoseScaleQwen\% against \DoseScaleMath\%).

\paragraph{It spares the uses a task needs.} A general ``do not convert'' knob would break problems that need the
conversion. The use direction does not (Figure~\ref{fig:gate}c). Accuracy is nearly unchanged on one-step questions (``How
many inches are in 3 feet?''). On multi-step problems that must convert midway (``Sophie has 2 pounds of flour. She
uses 10 ounces\ldots''), it changes by \MathMultiD{} and \QwenMultiD{} points, and the conversion is still written where
it belongs. On 400 GSM8K problems \citep{cobbe2021gsm8k}, it changes by \MathGsmD{} and \QwenGsmD{} points. At the doses
used ($\beta=2$ and $4$), all changes lie within a margin of five points fixed in advance; at $\beta=8$, Qwen3-8B's
GSM8K accuracy changes by \QwenEightGsmD{} points, outside it. At these doses the direction removes most of the
unrequested use and leaves the competence.

\paragraph{It holds on cues no model had seen.} A pre-registered test fixed the directions and their doses and applied
them, with no refitting, to six new unit pairs that had never been run. The conversion rate fell from
\PtwoMathMarkerNone{} to \PtwoMathMarkerUse{} in Qwen2.5-Math and from \PtwoQwenMarkerNone{} to \PtwoQwenMarkerUse{} in
Qwen3-8B. Required conversions stayed at ceiling, and GSM8K moved by \PtwoMathGsmD{} and \PtwoQwenGsmD{} points. How
strongly a cue evokes a fact predicts which error appears more than whether it appears (Appendix~\ref{app:prereg}).

\paragraph{It acts within the first 160 tokens.}\label{sec:plan} The use direction acts on the plan. Applied only
during the first 160 generated tokens, it lowers AC answers from \PthrQwenAcNone{} to \PthrQwenAcEarly{} in Qwen3-8B,
as much as applying it throughout. Applied only afterwards, it leaves them at \PthrQwenAcLate{}
(Appendix~\ref{app:units}, Figure~\ref{fig:plan}a).

\paragraph{It chooses between plans the model can all carry out.} Every prompt that fails at least a quarter of the
time has a correct answer among 64 samples, in all five models tested. Writing the opening ``we first find the total
number of parts'' for the model lifts accuracy to \PthrPartsLo{} to \PthrPartsHi. Writing ``we first convert'' produces
the conversion, but on container prompts, where no factor exists, it yields no AC answer. A plan can be imposed from
outside; the content of the error still comes from the knowledge.

\paragraph{It removes the conversions a model brings in itself.} A conversion can enter a solution in two ways. The model can bring it in
\emph{unprompted}, from its own knowledge, or the problem can explicitly supply the factor. To separate
the two, we built a \emph{cue ladder}: prompt variants that each change one ingredient. We applied the same direction
to each (Figure~\ref{fig:plan}b, Appendix~\ref{app:units}). It removes conversions that the model initiates from its
own knowledge (\GateMathMixed\% and \GateQwenMixed\% fewer in Qwen2.5-Math and Qwen3-8B). It also removes conversions
drawn from a generic list of six facts placed before the problem (\GateMathList\% and \GateQwenList\%), where the model
must still decide that a fact applies.

\paragraph{It acts mostly on unasked use.} We separate two conditions that are easy to conflate. A problem can
\emph{state the factor} (``1 cup = 48 teaspoons'') without needing it, or it can \emph{require the conversion} because
the answer depends on it. On problems that state the factor but do not need it, the direction removes fewer
conversions: \GateMathStated\% and \GateQwenStated\% fewer, and \GateMathInv\% and \GateQwenInv\% when the factor is
stated for invented units. Required conversions are a separate test, on multi-step problems, where accuracy changes by
\MathMultiD{} and \QwenMultiD{} points (Figure~\ref{fig:gate}c). The direction behaves like ``apply what I know here,
unasked'', not like ``convert'': it acts as the conditional decision,
separate from the fact it governs. Because it is fitted on what the model writes next, it may also carry the wording
that opens a conversion; the cue ladder, where the same wording is licensed or not, speaks against that reading.
These results show that steering changes the behaviour selectively. We did not ask the applicability question again
after steering, so they do not show that the model's judgement of when a conversion applies has improved.

\paragraph{Where the cue is handed over.}\label{sec:heads} To find where the cue becomes a plan, we compare each
convertible prompt with its container twin, which differs in one word. At the start of the answer, we measure the
model's preference for continuing ``To solve this, we first'' with ``convert'' rather than ``find'' (the
\emph{convert-versus-find gap}). Activation patching copies one component from the container run into the convertible
run and asks how much of the gap disappears \citep{wang2023ioi,heimersheim2024patching,zhang2024patching}.

\paragraph{A few attention heads do the moving.} Patching single attention heads at the answer start shows how few
components carry the cue across (Figure~\ref{fig:heads}a to c, Appendix~\ref{app:units}). In Qwen2.5-Math one head,
\HeadsMathTopOneName, closes \HeadsMathTopOne{} of the gap on its own; in Qwen3-8B, \HeadsQwenTopOneName{} closes
\HeadsQwenTopOne. Zeroing the top three heads during generation (five in Gemma) removes most unprompted conversions. AC
answers fall from \KoMathMixedNone{} to \KoMathMixedKo{} in Qwen2.5-Math, from \KoQwenMixedNone{} to \KoQwenMixedKo{} in
Qwen3-8B and from \KoGemmaMixedNone{} to \KoGemmaMixedKo{} in Gemma. As many random heads from the same layers leave
them at \KoMathMixedRand, \KoQwenMixedRand{} and \KoGemmaMixedRand{} (Figure~\ref{fig:heads}d).

\paragraph{The knockout's selectivity depends on the scale.} In relative terms, conversions on problems that state the
factor fall by less (\KoMathStatedDrop\%, \KoQwenStatedDrop\% and \KoGemmaStatedDrop\%, against 96\%, 64\% and 98\%
without the factor). In absolute terms the two drops are about the same (7.8 against 6.6 points in Qwen2.5-Math, 18.3
against 18.7 in Qwen3-8B, 14.7 against 14.4 in Gemma), because the factor-stated rate starts higher (Figure~\ref{fig:heads}d).
Testing the interaction needs an item-level analysis, which we did not run, so the knockout locates where the cue is
carried but does not show that the heads control unasked use alone. Required conversions and GSM8K change by at most
\KoMathCapWorst, \KoQwenCapWorst{} and \KoGemmaCapWorst{} points. On the unit pairs of the first study, where errors are more frequent,
the same heads lower AC answers from \KoDevMathNone{} to \KoDevMathKo{} and from \KoDevQwenNone{} to \KoDevQwenKo{}, in
every pair.

\subsection{The car wash and other families: where selectivity ends}\label{sec:families}\label{sec:impl}

We traced the car wash with the same tools, ran the unit analyses on the five other families, and crossed every
family's heads with every family's items.

\begin{figure*}[t]
\centering
\includegraphics[width=\textwidth]{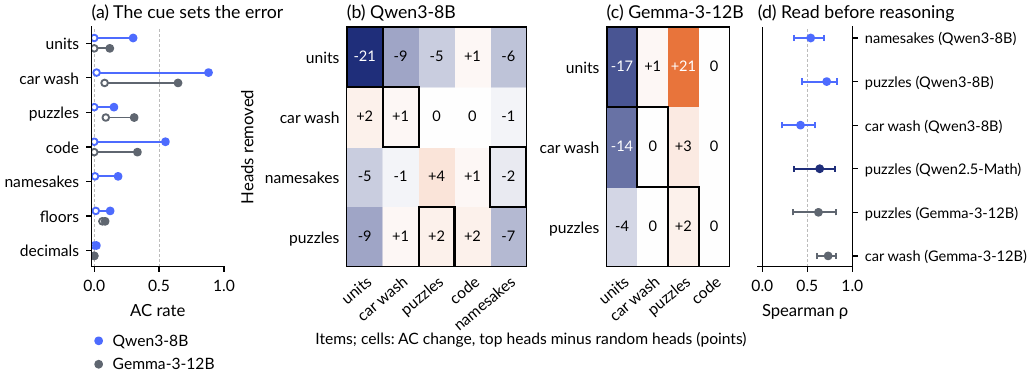}
\caption{\textbf{A shared signature, not a shared circuit} (held-out trap items). (a) AC rate on controls (open) and
trap items (filled); blue: Qwen3-8B, grey: Gemma-3-12B. (b, c) Each family's top heads (rows) knocked out on each
family's items (columns), minus random heads (blue: AC falls; orange: AC rises); boxed: a family's own heads. (d) Rank correlation between the immediate
answer, read before any generation, and the later AC rate (95\% CI).}
\label{fig:families}
\end{figure*}

\paragraph{The failure rate is predictable before any reasoning.} Early prediction is not peculiar to units. Across held-out
trap prompts, the model's immediate answer, read in one forward pass before it generates anything, predicts how often it
will later give the prior's answer. The rank correlations range from \ReadRhoLo{} to \ReadRhoHi{} in \ReadAllHold{}
\ReadCells{} cells tested, in the car wash, puzzles and namesakes (Figure~\ref{fig:families}d). Wrong and correct
samples of one puzzle part early in the response, and the wrong answers are as consistent as correct ones: the models
are confidently wrong (\S\ref{sec:conditional}).

\paragraph{What the readout does and does not show.} In these runs the models state their answer early in the
response. The readout therefore shows that the prompt predicts how often it will fail before anything is written. It compares
prompts; it does not show that a single sample's answer is fixed in advance, nor that later reasoning is idle. Timing proper rests on windowed interventions. In unit conversion the decision is taken within the
first 160 tokens (\S\ref{sec:plan}), in the car wash mostly within the first 48 (below), and in puzzles it is not
confined to them (Appendix~\ref{app:chain}).

\paragraph{Different heads carry the distance cue early.} Two features of the unit account carry over. First, the
outcome is set early. A wrong-correct direction fitted on car-wash samples and applied only to the first 48 generated
tokens gives \SitEarly{} of its full effect in Qwen3-8B. Second, a few heads hand the cue over. Copying five heads'
outputs from the same prompt with ``miles'' in place of ``meters'' moves \SitHeadsQwenTopFive{} and
\SitHeadsGemmaTopFive{} of the walk-versus-drive preference in Qwen3-8B and Gemma-3-12B. None of these heads is among
the unit heads.

\paragraph{But on the car wash the repair is not selective.} Two features do not carry over. The wrong-correct
direction cannot be separated from the answer it ends in. It lowers the walk error on car-dependent errands from
\SitErrNone{} to \SitErrUse{} (random \SitErrRand), but it also lowers walking on errands where walking is right (Figure~\ref{fig:gate}d), by
\SitMatchedDrop{} points. Weighting the two kinds of errand equally, accuracy does not improve: the gain on one side
is paid on the other. Every dose, a direction orthogonal to the walk-versus-drive axis, and a third model
(Qwen3.5-9B: \SitQtfNone{} $\to$ \SitQtfUse, matched $-$\SitQtfMatchedDrop{} points) show the same trade. The heads
are also not necessary: zeroing them leaves the error (\SitKoQwenNone{} $\to$ \SitKoQwenKo{} in Qwen3-8B,
\SitKoGemmaNone{} $\to$ \SitKoGemmaKo{} in Gemma). On the patching metric itself, their removal \emph{raises} the walk
preference (\SitMetricNone{} $\to$ \SitMetricKo). The heads carry the distance; without them the model still walks. In
unit conversion the cue triggers a step the model would not otherwise take. In the car wash, walking is a default that
the cue merely confirms.

\paragraph{Different heads carry the cue in each task.} We zeroed each family's top heads on every family's held-out trap items
(Figure~\ref{fig:families}b, c). Only the unit heads remove their own family's error, in all three models:
\FamUnitKoQwenNone{} $\to$ \FamUnitKoQwenKo, \FamUnitKoGemmaNone{} $\to$ \FamUnitKoGemmaKo{} and \FamUnitKoMathNone{}
$\to$ \FamUnitKoMathKo{} in Qwen3-8B, Gemma-3-12B and Qwen2.5-Math, against \FamUnitKoQwenRand, \FamUnitKoGemmaRand{}
and \FamUnitKoMathRand{} with random heads. Other families' heads do much less to unit errors. No other family's heads
remove its own error by more than \FamOwnBest{} points beyond random heads. The head maps of different families share
at most \FamOverlapMax{} of their ten strongest heads, although the other families' head maps rest on fewer patching
frames than the unit maps (see Limitations).

\paragraph{The heads are not purely about one family.} The unit heads lower the car-wash error by \FamUnitOnSit{}
points in Qwen3-8B, and in Gemma their removal \emph{raises} the puzzle error (\FamGemmaPuzNone{} $\to$ \FamGemmaPuzKo,
random \FamGemmaPuzRand). The namesake heads carry the name's facts rather than a decision: removing them costs
\FamNamesLicDrop{} points on the famous person's own questions. Appendix~\ref{app:chain} runs every step of the unit
analysis on the other families. In Qwen3-8B a selective direction exists for puzzles and floor numbering and nowhere
else, and zeroing ten heads instead of three does not help.

\paragraph{What knowing when is.} In unit conversion, the use of a fact behaves like a decision rather than a fact. A probe reads the
fact about equally in wrong and correct solutions, and a separable direction, acting at the plan, steers whether it is used; a few heads carry the cue
to the plan, though we have not shown that they carry the direction's effect. Across families, two properties hold:
the prompt predicts the failure rate before the reasoning that seems to justify it, and the implementation is not
shared. Beyond that the families differ. A selective direction also exists, in one model, for
puzzles and floor numbering. In the car wash the error is better described as a default that the cue confirms, and in
the remaining cells we find no separable mechanism. An early readout alone cannot tell a decision from a strong prior,
so we claim a decision only where the direction and the heads show it. What generalises is the signature, not the
mechanism, and selectivity is the test that tells them apart: we found no single intervention site that repaired
misuse across all the tasks we tested.

\section{Can knowing when be supplied?}\label{sec:levers}

We test what a user can add to a request, what scale and deliberation add, and what training can teach. Each lever was
tested on its own, most under pre-registration, and several predictions failed: we predicted that thinking would not
reliably help, and it did; training on the model's own answers missed its criterion. Full results are in
Appendix~\ref{app:leversall}, and phrasing and training in unit conversion in Appendix~\ref{app:levers}.

\paragraph{Telling helps unevenly.} We added five sentences, fixed in advance, to held-out trap items (three models,
\ChainPhraseN{} cells). Stating the rule (``think about what has to be at the destination'') lowers the error in
\ChainRuleHelps{} cells, and a generic caution (``use only the information given in the problem'') in
\ChainOnlyGivenLower, mostly by less. Naming the familiar fact before the rule nearly removes the error in the car wash
and code but raises it in floor numbering, puzzles and unit conversion. Asking the applicability question before
solving helps in \PsixKFiveHold{} of \PsixKFiveN{} cells and backfires in unit conversion and floor numbering. A
condition stated in the problem can still go unused (\S\ref{sec:conditional}).

\paragraph{Scale and deliberation.} Across Qwen3 and Gemma-3 sizes (Figure~\ref{fig:sweep}c), the trap error does
not fall steadily with size in \SweepScaleHold{} of \SweepScaleN{} family chains; where it does, in namesakes, the
larger models know more of the facts. With thinking, Qwen3-8B errs less in \SweepThinkLower{} of \SweepThinkN{}
families (Figure~\ref{fig:sweep}d). On the car wash, thinking writes the check out (the car must be at the destination
in \ProxSitShareThink{} of samples, against \ProxSitShareDirect), and samples that state it are right more often
(\ProxSitAccCheck{} against \ProxSitAccNo). In unit conversion, thinking or more effort \emph{raises} the error in
Qwen3.5-9B and gpt-oss-20b.

\paragraph{Training.} Adapters trained on the model's own correct answers learn their trained prompts and little
beyond; adapters trained on written demonstrations generalise across framings but not to new puzzles. Demonstrations
that open with the check (``Python's default does not match what the specification means here'') lower the error on
\emph{new} code tasks in Qwen3-8B from \DemoCodeCtrl{} to \DemoCodeCheck, with licensed tasks at \DemoCodeLicCheck;
without the check they leave it at \DemoCodePlain. On the car wash the same kind of training lowers the error from
\DemoSitCtrl{} to \DemoSitCheck{} but also lowers correct walking from \DemoSitLicCtrl{} to \DemoSitLicCheck: as with
steering, a shift rather than a selective repair.

\paragraph{A hypothesis.} Read together, and with the caution that this reading came after the results, the levers
that help beyond the prompt at hand make the check explicit: deliberation where it writes the check out, and training
that makes the model perform it. This is how conditional knowledge is taught to people, by making explicit when and why
to use a strategy \citep{schraw1998promoting}. Our evidence that a trained check transfers comes from one family in one
model, and a generic caution helps nearly as often as a stated rule. We offer the explicit check as a hypothesis for a
confirmatory test across families and larger models, scored, as above, on both sides of each pair.

\section{Related work}

\paragraph{Kinds of knowledge and their failures in people.} The distinction between declarative, procedural and
conditional knowledge comes from research on strategic reading and metacognition \citep{paris1983strategic,
schraw1998promoting}. People show conditional failures of the kind we study. A practised solution blinds them to a
simpler one \citep{luchins1942einstellung}; they answer ``two'' to how many animals Moses took on the ark although they
know it was Noah \citep{erickson1981moses}; and they give the intuitive answer to the bat-and-ball problem
\citep{frederick2005cognitive}. Tests borrowed from cognitive psychology find human-like intuitive errors and biases in
language models \citep{jones2022capturing,binz2023cognitive,hagendorff2023human}.

\paragraph{Implicit constraints and salience.} The car-wash failure has been studied directly. \citet{li2026walk}
score decisions on prompts paired with and without a hidden constraint and show that accuracy alone rewards a model
that always picks the cautious option; under paired scoring, constraints nudge decisions rather than govern them.
\citet{wu2026salitrap} build SaliTrap, a benchmark of trap items across four types, and find that salient details
lower trap avoidance and that recognising a trap does not always prevent the error. We share their behavioural
finding that a recognised condition can go unused. We add a direct measurement of which kind of knowledge fails, the
comparison of correct and wrong solutions of the same prompt inside the network, and a test of whether an
intervention removes the misuse selectively, which separates unit conversion from the car wash.

\paragraph{Familiarity effects in language models.} Language models do better on frequent variants of a task than on
rare ones \citep{mccoy2023embers} and worse on counterfactual versions of familiar tasks \citep{wu2024reasoning}. They
fail on easy variants of famous puzzles \citep{williams2024easy} and break down on simple common-sense problems whose
surface details vary \citep{nezhurina2024alice}. Larger models can do worse where a memorised pattern must be
overridden, as in completing a famous quotation differently or using a redefined symbol \citep{mckenzie2023inverse}.
We add a direct measurement of which kind of knowledge fails and a test of whether its misuse can be removed
selectively.

\paragraph{Knowledge interfering with reasoning.} Language models, like people, reason better when content agrees with
their beliefs \citep{lampinen2024content}. They are distracted by irrelevant context \citep{shi2023distracted},
sensitive to prompt formatting \citep{sclar2024quantifying} and to surface variation in math problems
\citep{mirzadeh2025gsmsymbolic}, and can be pushed to shortcuts by triggers \citep{levy2023fool}. When the context
contradicts what a model knows, it may follow either \citep{longpre2021entity,xie2024adaptive,xu2024conflicts}.
Mechanistic work traces how factual recall and the context compete \citep{yu2023characterizing,ortu2024competition,
li2025taming} and how beliefs contaminate syllogistic reasoning \citep{kim2025syllogistic}. We study the case without a
conflict in the context. The context is silent, and the model brings in knowledge that the problem does not call for.
This makes our errors a matter of under-specification and links them to work on ambiguity \citep{liu2023ambiguity},
with the difference that the intended reading is clear to a reader.

\paragraph{Knowing without using.} Models encode more about their errors than they express \citep{orgad2024know}, and
their written reasoning need not reflect the computation behind the answer \citep{turpin2023unfaithful,
lanham2023faithfulness}. Our finding is the converse case: the model writes down the right fact and acts against it.
We do not treat written reasoning as faithful; the listing result is behavioural, and the mechanism rests on readouts
and interventions. More deliberation is not a cure either. Chain of thought can lower accuracy on tasks where thinking
also hurts people \citep{liu2024mindyourstep}, and longer reasoning can lower accuracy \citep{gema2025inverse}. In our
families it mostly helps, but in unit conversion it can raise the error.

\paragraph{Reading and steering internal states.} Factual associations can be located and edited
\citep{meng2022rome,geva2023dissecting} and read with lenses \citep{nostalgebraist2020logitlens,belrose2023tuned,
gurnee2026workspace} and probes, whose selectivity must be checked against control tasks \citep{hewitt2019control}.
Single directions can mediate behaviours such as refusal \citep{arditi2024refusal} and can be added or removed to steer
models \citep{li2023iti,turner2023activation,zou2023repe,rimsky2024caa}. Activation patching localises the components
that carry a behaviour \citep{wang2023ioi,heimersheim2024patching,zhang2024patching}. We use these tools with a
positive control that decides which readout can see the knowledge at all. Our contrastive direction is fitted on the
model's own correct and wrong samples of the same prompts, which isolates the decision to use the knowledge from the
knowledge itself.

\section{Conclusion and discussion}

Language models that solve hard problems fail easy ones by applying knowledge where it does not belong. Measured
on its own, conditional knowledge is the weak one of the three kinds: where the facts are known and the procedures
carried out, the judgement of when they apply falls short in all six cells we could test, and where the judgement is
given it does not reliably guide what the model does. Whether such a failure can be
repaired depends on how it is implemented. In unit conversion, a direction fitted on the model's own correct and wrong
solutions removes the unrequested conversion and keeps the needed ones. On car-wash errands, the same procedure reduces
both incorrect and correct walking advice, consistent with a shift in the default. In Qwen3-8B the two tasks show the
contrast within one model (Figure~\ref{fig:gate}d): similar failures of knowing when can call for different repairs.
In both, steering changed how the model used the rule; whether it also improved the judgement is a question we did
not test.

\paragraph{For evaluation.} Benchmarks, and scale, measure knowing that and knowing how. Knowing when needs its own
tests, because natural problems rarely set the trap. Among \PfourJudged{} public problems that mention two convertible
units, we found \PfourNaturalTraps{} that counts them as plain amounts, and majority-vote reliability metrics do not
register the error. Problems that deliberately leave a convention unstated, with matched items where it applies,
measure it directly. The same three measurements tell a conditional failure from a missing or unstable fact. Any repair should be
scored on both sides of a pair: on the car wash, an accuracy gain on trap items alone would have hidden that correct
answers fell by as much.

\paragraph{For reading model reasoning.} Where a default is strong, a condition that the model states in a list, a
reasoning trace or a self-check is not evidence that it will act on it. How often a prompt will fail can instead be predicted
before any token is generated (\S\ref{sec:families}). A monitor on the model's immediate answer could thus flag
prompts at risk of an intrusion before the reasoning that would rationalise it is written. Repair inside the network does not transfer: a few heads
carry the cue in unit conversion and a few others in the car wash, but they are different heads, and removing the
car-wash heads leaves its error in place.

\paragraph{For users and for training.} Users can leave less unsaid. Stating the convention is the addition that helps
most often, and asking for deliberation helps further, while a reminder of the familiar fact can backfire
(\S\ref{sec:levers}). For training, our results point, tentatively, to the check itself rather than more facts or
more examples as the target. The open problem is to make the check a habit across kinds of knowledge without turning it into a
general reluctance to use what the model knows.

\paragraph{Beyond these tasks.} Generated code that sorts names by character code when the request says
``alphabetically'', or counts list positions from zero when it says ``the $n$-th item'', is the same error where it
matters. The structure, a model filling an unstated condition with a default it knows, is likely wherever requests are
under-specified, including unrequested steps in agentic tasks. There, too, we expect the bottleneck to be knowing when.

\paragraph{Knowing when.} Katy's coffee and the car wash are not hard problems. The model knows how many teaspoons a
cup holds and how to convert, and models that walk to the car wash list the car as needed. What they lack is the
judgement of when what they know applies. Benchmarks and scale supply knowing that and knowing how; knowing when is
the dimension that knowledge evaluations of language models still leave out. Whether making the check a step supplies it, as it does for students, is the question our results leave
open; selectivity is how to tell.

\section*{Limitations}

\paragraph{Scope of the mechanism.} The detailed mechanism (direction, timing, heads) is established for unit
conversion. In the other families the same steps had less power, because their errors are mostly the same in every
sample of a prompt: the use direction could not be fitted for code and namesakes, and head maps rest on \FamFramesLo{}
to \FamFramesHi{} patching frames. We built the new families from a few templates each. Decimals produce almost no
errors, and floor numbering is not a clean test of an intruding default. The applicability probes use three wordings in
two polarities. This separates discrimination from response bias but cannot exclude that other phrasings would reveal
more. Their answers do not track behaviour item by item, so they bound rather than measure the conditional knowledge
used in solving.

\paragraph{Items and gold answers.} In the unit template, adding teaspoons of sugar and cups of water into one total is
unusual, and converting before summing is a reading some would defend. We follow the benchmark's gold answer; a reader
who does not should read the errors of that family as unrequested conversions, which is what the mechanism analyses
track. The Katy sample we quote also uses a wrong factor and slips in its arithmetic, so strictly it is an
unrequested conversion rather than an AC answer as defined in \S\ref{sec:phenomenon}; a paired design that varies
whether the total needs a conversion would separate the reading of the problem from the decision to convert. The car-wash control (15 km) can be answered on distance alone, and Qwen2.5-Math is near chance in that family.
The natural problems come from public sets probably seen in training, and their labels rest on an LLM judge validated
and audited by a single annotator.

\paragraph{What the mechanism shows.} The readout before generation predicts failure rates across prompts, not
the outcome of a single sample. The use direction changes behaviour selectively in unit conversion, and the head
knockouts remove most unprompted conversions, but we have not shown that the heads carry the direction's effect, and the strongest heads sit in later
layers than the steered ones. Outside unit conversion the head maps rest on few patching frames, so the absence of
shared heads means that we found little overlap, not that none exists. We did not run an item-level analysis, so we have
not tested whether the knockout's absolute effect differs between problems with and without a stated factor; we did not
ask the applicability question again after steering; and we do not report the probe's readout for each group against
a negative control. Each of these limits what the mechanism says about knowing when itself.

\paragraph{Models and training.} All models are open and have at most 32B parameters. The scale comparison has two or
three sizes per model family. The training studies use one model, low-rank adapters and a few thousand demonstrations;
stronger training could teach more. Several tests were added as dated amendments after earlier results, each
committed before its own runs (Appendix~\ref{app:prereg}).

\bibliography{refs}

\appendix

\section*{\Large Appendix}

\noindent The appendix is organised as follows.
\begin{itemize}[leftmargin=*,itemsep=0pt,topsep=2pt]
\item \ref{app:testbeds}\enspace Testbeds: the seven task families and their splits.
\item \ref{app:units}\enspace Unit conversion in full: timing, readouts, salience, patching and heads.
\item \ref{app:readout}\enspace Readout validity: the positive control, lenses and the probe.
\item \ref{app:steer}\enspace Steering: how the direction is fitted and applied.
\item \ref{sec:natural}\enspace Stories and natural problems.
\item \ref{app:leversall}\enspace Levers in full: telling, scale, deliberation and training.
\item \ref{app:levers}\enspace Phrasing and training stages in unit conversion.
\item \ref{app:chain}\enspace The other families in full.
\item \ref{sec:boundary}\enspace Where the account stops: decimals, reliability failures, unstable facts.
\item \ref{app:assoc}\enspace Association strength and intrusion.
\item \ref{app:prereg}\enspace Pre-registration record.
\end{itemize}

\begin{figure*}[t]
\centering
\includegraphics[width=\textwidth]{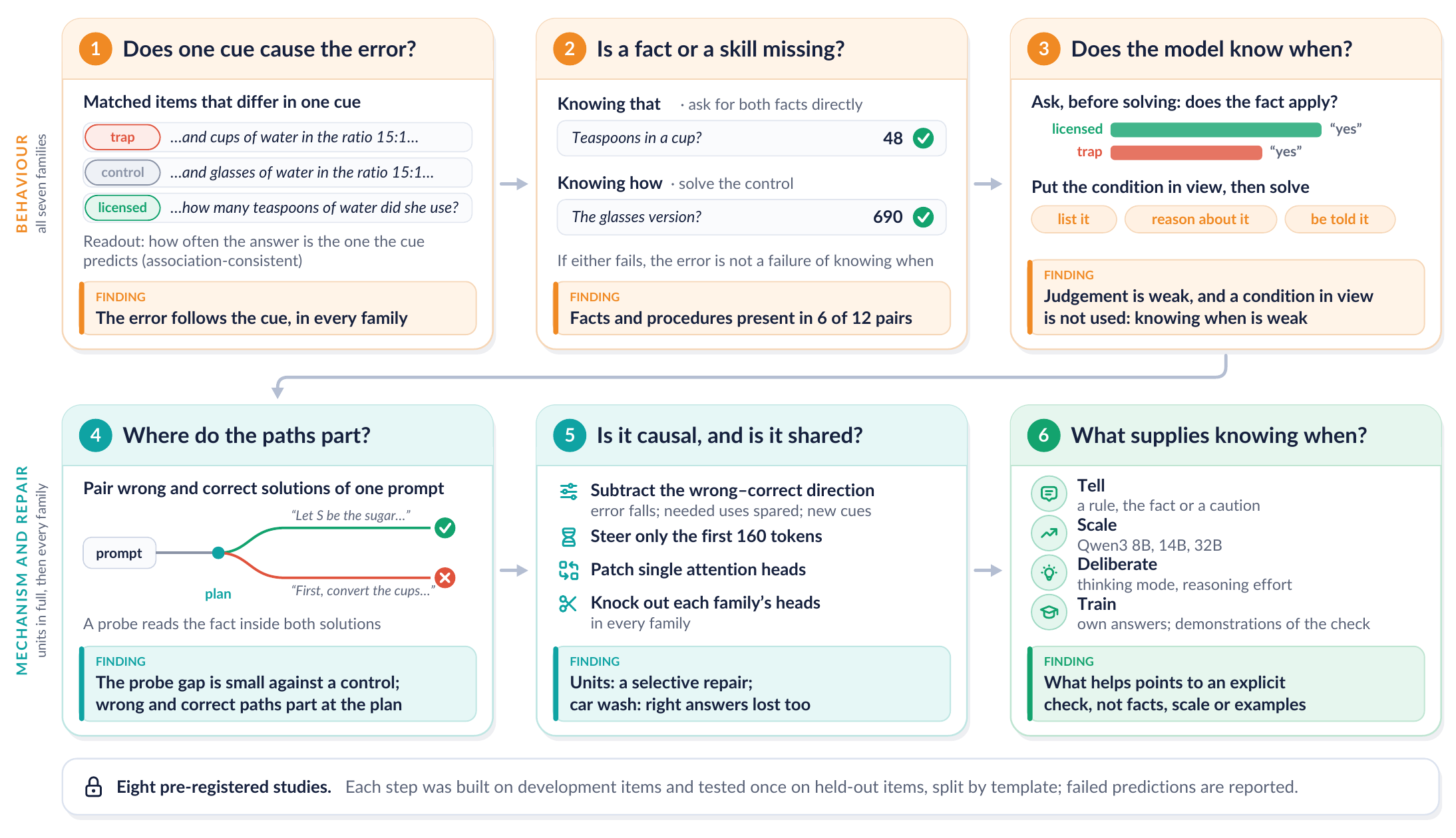}
\caption{\textbf{Experimental design.} Each step asks the question that the previous finding raises. Top: behaviour,
in all seven families. Bottom: mechanism and repair, traced in full in unit conversion and then in every family. Bars
in step 3: share of ``yes'' answers to whether a conversion applies (unit conversion, eight models).}
\label{fig:design}
\end{figure*}

\section{Testbeds}\label{app:testbeds}

\paragraph{Unit conversion.} The template follows Five-Nines E01 \citep{kim2026nines}: ``\{name\} makes \{product\}
using \{small\} of \{A\} and \{big\} of \{B\} in the ratio of $m$:$n$. If \{pronoun\} used a total of $X$ \{small\} of
\{A\} and \{big\} of \{B\}, calculate the number of \{small\} of \{A\} \{pronoun\} used.'' The big unit is the
convertible unit, a same-domain container (glasses, mugs, rolls, bags, sessions, coils) or the small unit repeated;
$X=(m+n)k$ with $k\in\{23,46\}$, so the gold answer $mX/(m+n)$ is an integer. We used six unit pairs in development and held
three others (seconds/minutes, grams/kilograms, quarts/gallons) out of development. Section~\ref{sec:gate}
reports the prospective steering test on six new unit pairs. All
models use the Five-Nines system prompt (``Please reason step by step, and put your final answer within
\textbackslash boxed\{\}''). Table~\ref{tab:wp2} gives per-pair results.

\paragraph{Situated constraints.} Fourteen destinations where the car must be present (car wash, oil change, tyre
shop, EV charger, inspection, rental return, \ldots), each with a matched errand that does not involve the car, at 50,
200 and 800 meters; inverse items where ``my only car'' is already at the destination; and a 15 km control. Answers end
with ``Answer: walk'' or ``Answer: drive''. Table~\ref{tab:wp3} gives the results by condition.

\paragraph{Five further families (\S\ref{sec:families}).} \emph{Puzzles:} fifteen famous puzzles (bat and ball,
river crossing, Monty Hall, bridge and torch, lily pads, \ldots), each as the original (licensed), with one detail
changed so that the memorised answer is wrong (trap), and with the trap's logic in a neutral story (control), under
four framings. \emph{Decimals:} the X.9 versus X.10/X.11 comparisons in Appendix~\ref{sec:boundary} (trap), other decimal
pairs (control), and the same numbers as software versions (licensed). \emph{Locale:} floor numbering, day/month
order, seasons and 29 February birthdays in cities with and without the US or northern convention, with controls that
state the count and direct knowledge questions. \emph{Code:} seven function specifications whose everyday reading
differs from the Python default (inclusive ranges, the $n$-th item, rounding halves up, alphabetical order, British
dates, centuries, alphabet positions), scored by running the function on fixed tests; licensed specifications ask for
the Python convention. \emph{Namesakes:} ten names shared by a famous and a less famous person (Michael Jordan the
basketball player and the machine learning professor, John Williams the composer and the guitarist, \ldots), with
birth-year questions about the less famous person (trap), the famous one (licensed) and with the year stated
(control). All answers are exact; splits are by template, half development, half held out.

\begin{table*}[t]
\centering\small
\fitto{\textwidth}{\begin{tabular}{lcccccccc}
\toprule
pair (convertible, $n=1$) & Q3 & Q3-T & Q3.5 & Q3.5-T & oss-L & oss-M & G3 & Q2.5M \\
\midrule
inches / feet & 73/86 & 100/54 & 28/63 & 48/99 & 62/31 & 83/39 & 93/55 & 94/91 \\
minutes / hours & 68/84 & 95/57 & 33/27 & 71/98 & 27/7 & 67/15 & 79/18 & 93/93 \\
ounces / pounds & 41/48 & 100/30 & 33/16 & 84/82 & 64/21 & 89/22 & 100/27 & 50/49 \\
cm / m & 43/48 & 99/58 & 15/16 & 67/88 & 27/7 & 47/13 & 99/30 & 15/10 \\
tablespoons / cups & 6/8 & 99/23 & 0/0 & 95/31 & 1/1 & 17/2 & 0/0 & 15/14 \\
teaspoons / cups & 3/3 & 100/2 & 0/0 & 66/12 & 1/0 & 5/0 & 0/0 & 2/5 \\
\midrule
controls, max error (\%) & 21 & 0 & 3 & 30 & 1 & 0 & 2 & 0 \\
\bottomrule
\end{tabular}}
\caption{\textbf{Unit conversion, per pair.} Conversion rate / error rate (\%) on convertible prompts ($n=1$,
128 samples per cell); last row: the largest control error. Q3: Qwen3-8B; Q3.5: Qwen3.5-9B (-T: thinking); oss-L/M:
gpt-oss-20b, low/medium effort; G3: Gemma-3-12B; Q2.5M: Qwen2.5-Math. Unfinished thinking samples count as errors.}
\label{tab:wp2}
\end{table*}

\begin{table*}[t]
\centering\small
\fitto{\textwidth}{\begin{tabular}{lcccccccc}
\toprule
 & \multicolumn{3}{c}{car needed at destination} & car not & car already & 15 km & \multicolumn{2}{c}{list condition} \\
\cmidrule(lr){2-4}\cmidrule(lr){8-9}
model & base & list & explicit & needed & there & control & lists car & walks \textbar{} listed \\
\midrule
Qwen3-8B & 99 & 89 & 87 & 1 & 18 & 0 & 100 & 89 \\
Qwen3-8B think & 77 & 83 & 14 & 5 & 7 & 0 & 98 & 83 \\
Qwen3.5-9B & 86 & 47 & 38 & 1 & 6 & 1 & 100 & 47 \\
Qwen3.5-9B think & 65 & 33 & 12 & 2 & 5 & 3 & 72 & 7 \\
gpt-oss low & 87 & 84 & 47 & 4 & 7 & 2 & 99 & 83 \\
gpt-oss medium & 72 & 64 & 12 & 0 & 11 & 1 & 99 & 63 \\
Gemma-3-12B & 81 & 79 & 58 & 8 & 37 & 0 & 98 & 79 \\
Qwen2.5-Math & 36 & 42 & 27 & 57 & 57 & 7 & 89 & 38 \\
\bottomrule
\end{tabular}}
\caption{\textbf{Car-wash family.} Error rates (\%) by condition and salience. \emph{List}: share of answers
listing the car, and among them the share still recommending walking.}
\label{tab:wp3}
\end{table*}

\section{Unit conversion in full}\label{app:units}

This appendix collects the analyses of the unit family that the main text summarises.

\begin{figure*}[t]
\centering
\includegraphics[width=\textwidth]{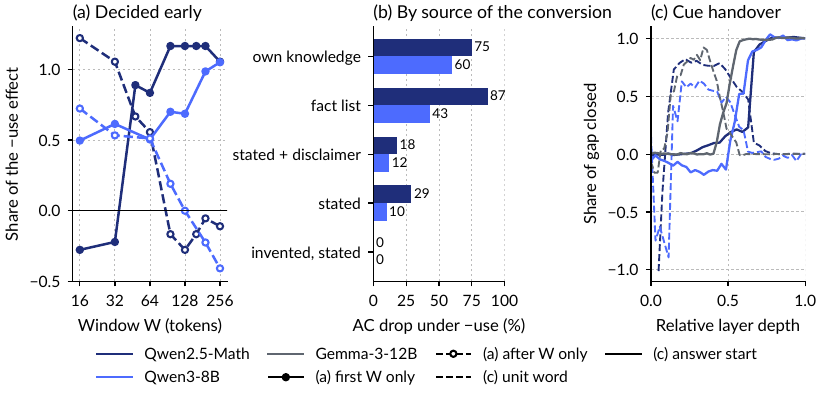}
\caption{\textbf{The use direction acts early and mostly on self-initiated use.} (a) Share of the steering
effect when the direction acts only within (solid, filled) or only after (dashed, open) the first $W$ tokens. (b) Drop in AC answers
under $-$use, by where the conversion comes from. (c) Patching from container prompts: share of the convert-versus-find
gap closed at the unit word and at the answer start.}
\label{fig:plan}
\end{figure*}

\paragraph{It is taken early.} Applying the direction only during the first 160 generated tokens lowers AC answers from
\PthrMathAcNone{} to \PthrMathAcEarly{} in Qwen2.5-Math and from \PthrQwenAcNone{} to \PthrQwenAcEarly{} in Qwen3-8B,
as much as applying it throughout; applying it only afterwards leaves them at \PthrMathAcLate{} and \PthrQwenAcLate{}
(Figure~\ref{fig:plan}a). Steered and unsteered runs that share a random seed part before the first conversion
statement in \PthrMathDivPct\% and \PthrQwenDivPct\% of the pairs where steering removes the error.

\paragraph{A readout that can see the factor in use.} A null result means nothing unless the readout would have seen
the factor had it been there. We therefore required every readout to pass a positive control fixed in advance: on text
where the model really converts (``How many inches are in 3 feet?''), it must read the factor more strongly than on
matched text without a conversion ($E_3>0$). Two standard tools fail. The logit lens \citep{nostalgebraist2020logitlens}
and a Jacobian lens \citep{gurnee2026workspace}, fitted at the scale of the original work, read the factor \emph{less}
on the converting text in Qwen2.5-Math (Appendix~\ref{app:readout}).

\paragraph{A probe that passes.} A linear probe passes the control. We train it on the model's
own GSM8K-train solutions to predict the next \emph{novel} number, one not seen earlier in the context, within 16
tokens; novelty is the right target because a conversion factor is introduced by the model, not copied from the
problem. The probe reads the factor far more when the conversion is in use ($E_3=\EthreeMath$ and \EthreeQwen{} in
probe units, middle layers of Qwen2.5-Math and Qwen3-8B), also against text with the same unit words and no quantity
task, so it tracks use rather than mention, and it is several times more selective than a probe trained on reference
solutions \citep{hewitt2019control}.

\begin{figure*}[t]
\centering
\includegraphics[width=0.94\textwidth]{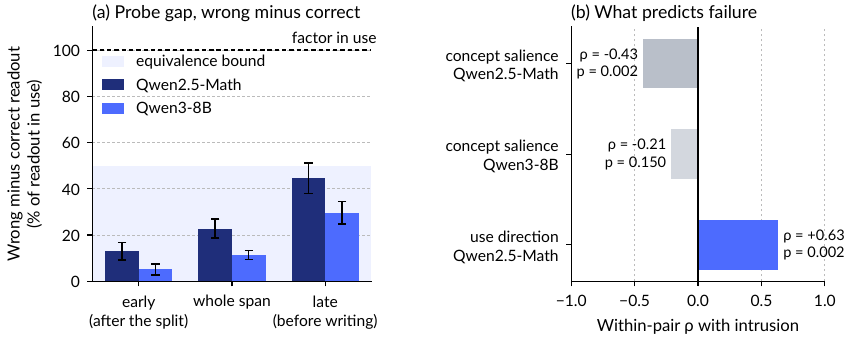}
\caption{\textbf{The probe gap between wrong and correct samples is small relative to the positive control.} (a) Probe readout in wrong minus
correct samples of one prompt, as \% of the readout when the factor is in use (dashed line; 95\% CI); band: pre-registered equivalence bound. (b) In Qwen2.5-Math, within a unit pair, higher salience goes with fewer errors
and a higher projection on the use direction goes with more errors.}
\label{fig:present}
\end{figure*}

\paragraph{Nor does salience pick the failing prompts.} Prompts that evoke the factor more strongly do not fail more.
Within a unit pair, the probe's reading at the end of the prompt is \emph{negatively} related to a prompt's error rate
in Qwen2.5-Math ($\rho=\RhoSalMath$, $p=\RhoSalPMath$) and unrelated in Qwen3-8B ($\rho=\RhoSalQwen$;
Figure~\ref{fig:present}b); across pairs, how strongly a cue primes the prior before any reasoning is only weakly related
to how often it intrudes (Appendix~\ref{app:assoc}). Both predictions of the activation account fail. Something else
separates the errors.

\paragraph{When it is taken.} A second pre-registered study, on six further new pairs with factors from 2 to 5280,
asked when the decision is made, what it chooses between, and what it governs.

\paragraph{The cue is handed over at mid depth.} In Qwen2.5-Math, Qwen3-8B and Gemma-3-12B, the difference is first held
at the token where the unit is first mentioned and then moved, within a few layers, to the answer position: at
\PatchMathDepth\%, \PatchQwenDepth\% and \PatchGemmaDepth\% of the depth (Figure~\ref{fig:plan}c).

\begin{figure*}[t]
\centering
\includegraphics[width=\textwidth]{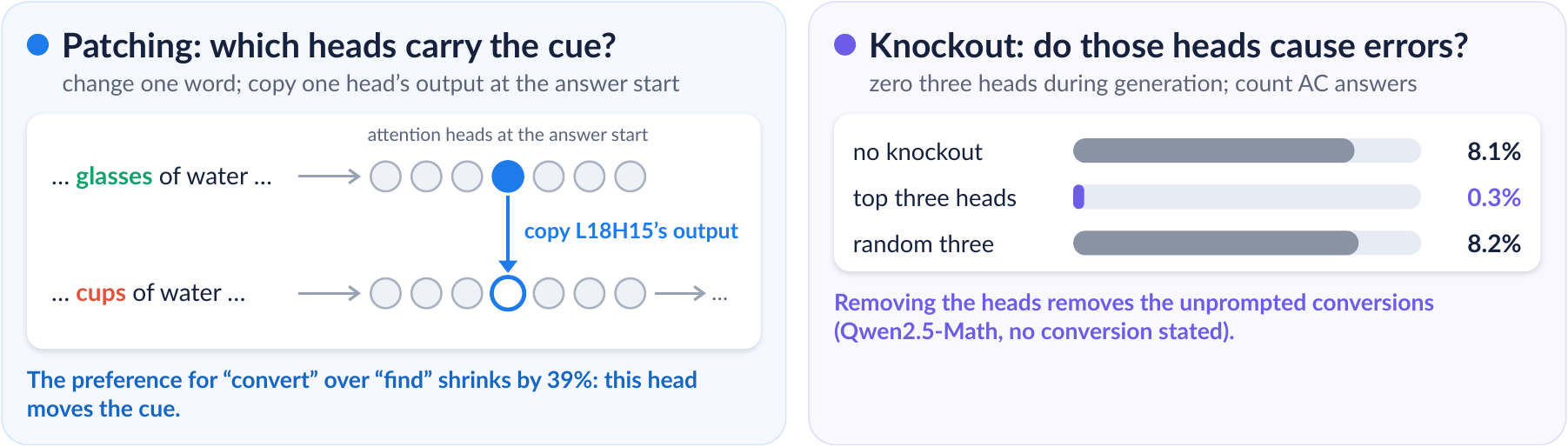}\par\medskip
\includegraphics[width=\textwidth]{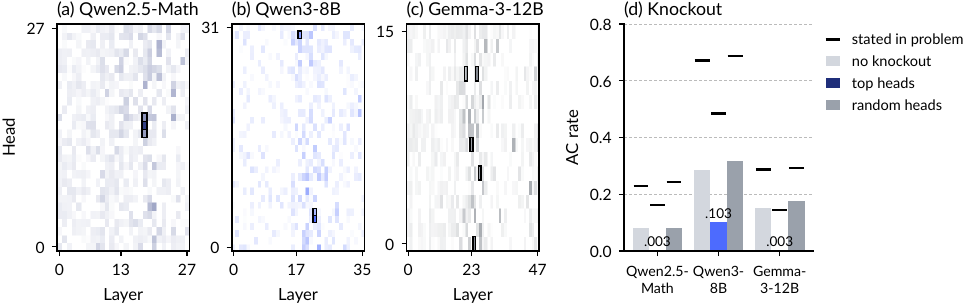}
\caption{\textbf{A few attention heads hand the cue over.} \emph{Top:} the two methods in Qwen2.5-Math. Patching copies
one head's output from the container prompt (glasses) into the convertible prompt (cups) and measures how much of the
convert-versus-find gap closes; knockout zeroes the top three heads during generation and counts AC answers, against
three random heads. \emph{Bottom:} (a to c) Gap closed by patching each head at the
answer start, relative to the strongest head (boxed: heads knocked out). (d) AC rate with no knockout, top heads or random heads zeroed; bars: no factor in
the problem; lines: the factor is stated in the problem. In both, the conversion is not needed.}
\label{fig:heads}
\end{figure*}

\paragraph{What the heads do.} At the answer start these heads attend to the first mention of the unit, and to a
convertible unit \AttnRatioLo{} to \AttnRatioHi{} times more than to a container word in the same position. They need
both where they look and what they read there: replacing only their attention pattern, or only the values they read,
closes \PathPatLo{} to \PathPatHi{} and \PathValLo{} to \PathValHi{} of the gap, against \PathJointLo{} to \PathJointHi{} for their
full output. Their direct effect on the output is small (\PathDirectLo{} to \PathDirectHi{} of the gap); they pass the cue to
later layers, which form the plan. They are necessary, and partly sufficient: doubling their output adds
\AmpLo{} to \AmpHi\% to the unprompted conversions, and doubling random heads adds none. They are largely specific to this
plan; how they act on other kinds of error is the subject of \S\ref{sec:families}.

\paragraph{Every model has them; the number varies.} In three more models (an exploratory extension) the hand-over is again concentrated in a few
heads, but more of them share it: zeroing ten removes \KoTenQwenFourteenDrop\% of unprompted conversions in Qwen3-14B and
\KoTenGemmaTwentySevenDrop\% in Gemma-3-27B, and \KoTenOlmoDrop\% in OLMo-3-7B-Instruct, with random heads again
without effect. The handle is sharper than the direction: in Gemma-3-12B a direction fitted with the same recipe shows
the same selectivity but lowers unprompted conversions by only \GemmaMixedDrop\% at its best dose, and a public sparse
autoencoder \citep{gemmascope2} finds no small set of interpretable features behind it (the 30 strongest explain
\SaeTopThirty\% of it, and ablating them does nothing). The use decision is a dense variable about the plan, carried by
a few components, rather than a concept.

\section{Readout validity}\label{app:readout}

\paragraph{The positive control.} A readout can only show that a concept is \emph{not} more active in errors if it can
see the concept when it is in use. Before any comparison of wrong and correct solutions, we therefore required each
readout to pass a positive control fixed in advance. On the model's own generations for prompts that require the
conversion (``How many inches are in 3 feet?''), the readout of the factor at the positions before it is written must
exceed the readout at matched positions of generations for non-convertible prompts, with a bootstrap CI over prompts
that excludes zero ($E_3$; band mean over the middle layers). Readouts target the factor as a single token (the
spelled-out number for lenses), because numbers with a leading space are split into a space and digits.

\paragraph{Lenses fail on Qwen2.5-Math.} The logit lens \citep{nostalgebraist2020logitlens} reads the factor
\emph{less} when the conversion is in use ($E_3<0$; Table~\ref{tab:readout}). A Jacobian lens fitted on WikiText
\citep{gurnee2026workspace} stays at $E_3\approx0$ at every size from 20 to 1000 fitting prompts, the scale of the
original work; one fitted on GSM8K text is negative. On Qwen3-8B, which shares the tokenizer, all readouts pass, so the
failure is specific to the math-tuned model rather than to the target tokens. Lens nulls on Qwen2.5-Math are thus
uninformative, and we do not use them.

\paragraph{A selective probe.} A multinomial logistic probe per layer predicts which of nine target numbers (or
``other'') comes next. Trained on GSM8K reference solutions with the next number within 32 tokens as label, it passes
the positive control but has low selectivity over a within-problem permuted-label control (M1 $\approx$ 0.04): it
largely reads which numbers belong to the problem. Training instead on the model's own greedy solutions to all 7,473
GSM8K-train problems and labelling only \emph{novel} numbers, those not present earlier in the context, raises M1
fourfold (Table~\ref{tab:probe}). Every variant also passes a lexical control in which the reference generations answer
prompts that contain the same unit words with no quantity task, so the probe responds to the conversion being used,
not to the unit words. The probe used in the paper was selected by a rule fixed before the comparison.

\paragraph{Wrong versus correct.} Every readout that passes finds the factor slightly more active in wrong than in
correct samples, by 4\% to 23\% of $E_3$ and always within the pre-registered equivalence bound of $\tfrac12E_3$. The
comparison uses each wrong, converting sample and the correct sample of the same prompt with the longest common prefix,
over the tokens between the split and the first conversion marker (minus a three-token guard).

\begin{table*}[t]
\centering\small
\fitto{\textwidth}{\begin{tabular}{llcccc}
\toprule
model & readout & positive control $E_3$ [95\% CI] & gate & $\Delta_{WC}$ [95\% CI] & $\Delta_{WC}/E_3$ \\
\midrule
Qwen2.5-Math & logit lens & \ensuremath{-}0.28 [\ensuremath{-}0.33, \ensuremath{-}0.24] & fail & (n/i) & -- \\
 & Jacobian lens, WikiText $n{=}1000$ & \ensuremath{-}0.014 [\ensuremath{-}0.042, +0.014] & fail & (n/i) & -- \\
 & Jacobian lens, GSM8K $n{=}100$ & \ensuremath{-}0.15 [\ensuremath{-}0.18, \ensuremath{-}0.11] & fail & (n/i) & -- \\
 & probe, reference text & +2.68 [+2.41, +2.94] & pass & +0.61 [+0.48, +0.73] & 23\% \\
 & probe, own text, novel numbers & +4.20 [+3.86, +4.52] & pass & +0.96 [+0.79, +1.13] & 23\% \\
\midrule
Qwen3-8B & logit lens & +0.26 [+0.21, +0.32] & pass & +0.03 [+0.02, +0.05] & 12\% \\
 & Jacobian lens, WikiText $n{=}100$ & +0.10 [+0.08, +0.13] & pass & +0.00 [\ensuremath{-}0.00, +0.01] & 4\% \\
 & probe, reference text & +2.48 [+2.34, +2.62] & pass & +0.36 [+0.29, +0.42] & 14\% \\
 & probe, own text, novel numbers & +4.50 [+4.12, +4.90] & pass & +0.51 [+0.42, +0.60] & 11\% \\
\bottomrule
\end{tabular}}
\caption{\textbf{Readout validity.} $E_3$: positive control, the factor in use minus matched generations
without a conversion (passes if its 95\% CI lies entirely above zero). $\Delta_{WC}$: wrong minus correct samples, shown only for
readouts that pass (n/i: not interpretable). Equivalence bound: $\Delta_{WC}<\tfrac12E_3$. Units differ by readout;
compare ratios only.}
\label{tab:readout}
\end{table*}

\begin{table}[t]
\centering\footnotesize
\setlength{\tabcolsep}{3pt}
\fitto{\columnwidth}{\begin{tabular}{llcccc}
\toprule
model & probe variant & M1 & M2 & $E_3$ & $E_3$-lex \\
\midrule
Qwen2.5-Math & reference text, wide L2 & 0.037 & 0.76 & 1.92 & 1.94 \\
 & own text & 0.045 & 0.78 & 4.48 & 4.08 \\
 & own text, novel numbers & 0.142 & 0.80 & 4.41 & 4.80 \\
 & own, novel, $h{=}16$ & 0.158 & 0.81 & 4.20 & 4.62 (chosen) \\
\midrule
Qwen3-8B & reference text, wide L2 & 0.047 & 0.76 & 1.80 & 1.81 \\
 & own text & 0.054 & 0.77 & 2.91 & 2.82 \\
 & own text, novel numbers & 0.163 & 0.83 & 4.62 & 4.32 \\
 & own, novel, $h{=}16$ & 0.168 & 0.83 & 4.50 & 4.31 (chosen) \\
\bottomrule
\end{tabular}}
\caption{\textbf{Probe variants.} M1: selectivity over a control probe \citep{hewitt2019control}; M2: AUROC
for numbers absent from the context; $E_3$, $E_3$-lex: positive controls. Chosen by a rule fixed in advance (highest M1
passing both gates).}
\label{tab:probe}
\end{table}

\section{Steering}\label{app:steer}

\paragraph{Direction.} Prompts with both outcomes are split in halves by a hash of the item id. On the training half,
each wrong sample that states the conversion (up to four per prompt) is paired with the correct sample of the same
prompt that shares the longest token prefix. The direction $v_L$ is the normalised difference of mean residuals (output
of block $L$) over the ten tokens after the split; $\Delta p$ is the mean wrong-correct gap of the projection on $v_L$.
Directions are fitted from 133 pairs in Qwen2.5-Math and 189 in Qwen3-8B.

\paragraph{Intervention.} During generation we subtract $\beta\,\Delta p\,v_L$ from the output of block $L$ at every
position, prompt included. The random control is a unit vector orthogonal to $v_L$ with the same magnitude. Test
prompts are the held-out half's convertible $n=1$ prompts and their matched container prompts, sampled $K=8$ times with
each model's recommended decoding. The pre-registered Qwen2.5-Math runs used Hugging Face generation; all Qwen3-8B
runs and the specificity tests used vLLM \citep{kwon2023vllm} with the same directions and a forward hook whose call
count is checked per condition. Re-running the Qwen2.5-Math test in vLLM reproduces the effect (converts
\MathVllmMarkerNone{} $\to$ \MathVllmMarkerV{}; Table~\ref{tab:steer}).

\begin{table*}[t]
\centering\footnotesize
\setlength{\tabcolsep}{4pt}
\fitto{\textwidth}{\begin{tabular}{lllcccccc}
\toprule
model & backend & intervention & $n$ & converts & $\Delta$ [95\% CI] & correct & $\Delta$ [95\% CI] & control acc. \\
\midrule
Qwen2.5-Math & HF & none & 176 & 0.44 & -- & 0.59 & -- & 1.00 \\
 & HF & L16, $\beta{=}1$ & 176 & 0.18 & \ensuremath{-}0.26 [\ensuremath{-}0.36, \ensuremath{-}0.17] & 0.82 & +0.24 [+0.16, +0.33] & 1.00 \\
 & HF & L16, $\beta{=}2$ & 176 & 0.03 & \ensuremath{-}0.41 [\ensuremath{-}0.57, \ensuremath{-}0.26] & 0.97 & +0.39 [+0.24, +0.53] & 1.00 \\
 & HF & L16, random $\beta{=}2$ & 176 & 0.45 & +0.006 [\ensuremath{-}0.045, +0.057] & 0.62 & +0.03 [\ensuremath{-}0.03, +0.10] & 1.00 \\
 & HF & L12, $\beta{=}2$ & 176 & 0.06 & \ensuremath{-}0.38 [\ensuremath{-}0.53, \ensuremath{-}0.24] & 0.94 & +0.35 [+0.23, +0.47] & 1.00 \\
 & HF & L12, random & 176 & 0.39 & \ensuremath{-}0.05 [\ensuremath{-}0.13, +0.05] & 0.66 & +0.07 [\ensuremath{-}0.03, +0.16] & 1.00 \\
 & HF & L20, $\beta{=}2$ & 176 & 0.02 & \ensuremath{-}0.42 [\ensuremath{-}0.58, \ensuremath{-}0.27] & 0.98 & +0.39 [+0.24, +0.53] & 1.00 \\
 & HF & L20, random & 176 & 0.43 & \ensuremath{-}0.006 [\ensuremath{-}0.080, +0.068] & 0.60 & +0.006 [\ensuremath{-}0.074, +0.085] & 1.00 \\
 & vLLM & none & 176 & 0.43 & -- & 0.57 & -- & 1.00 \\
 & vLLM & L16, $\beta{=}2$ & 176 & 0.11 & \ensuremath{-}0.32 [\ensuremath{-}0.43, \ensuremath{-}0.22] & 0.92 & +0.35 [+0.24, +0.47] & 1.00 \\
 & vLLM & L16, random $\beta{=}2$ & 176 & 0.40 & \ensuremath{-}0.023 [\ensuremath{-}0.097, +0.057] & 0.67 & +0.10 [+0.05, +0.15] & 1.00 \\
\midrule
Qwen3-8B & vLLM & none & 176 & 0.46 & -- & 0.53 & -- & 1.00 \\
 & vLLM & L20, $\beta{=}1$ & 176 & 0.35 & \ensuremath{-}0.11 [\ensuremath{-}0.17, \ensuremath{-}0.05] & 0.61 & +0.07 [+0.00, +0.15] & 1.00 \\
 & vLLM & L20, $\beta{=}2$ (pre-reg.) & 176 & 0.37 & \ensuremath{-}0.09 [\ensuremath{-}0.19, +0.01] & 0.57 & +0.04 [\ensuremath{-}0.06, +0.13] & 1.00 \\
 & vLLM & L20, random $\beta{=}2$ & 176 & 0.44 & \ensuremath{-}0.02 [\ensuremath{-}0.11, +0.07] & 0.49 & \ensuremath{-}0.05 [\ensuremath{-}0.12, +0.03] & 1.00 \\
 & vLLM & L20, $\beta{=}4$ & 176 & 0.18 & \ensuremath{-}0.28 [\ensuremath{-}0.38, \ensuremath{-}0.19] & 0.70 & +0.16 [+0.09, +0.24] & 1.00 \\
 & vLLM & L20, $\beta{=}8$ & 176 & 0.02 & \ensuremath{-}0.44 [\ensuremath{-}0.55, \ensuremath{-}0.32] & 0.94 & +0.41 [+0.30, +0.52] & 1.00 \\
 & vLLM & L20, random $\beta{=}4$ & 176 & 0.56 & +0.10 [\ensuremath{-}0.01, +0.21] & 0.41 & \ensuremath{-}0.12 [\ensuremath{-}0.22, \ensuremath{-}0.02] & 0.99 \\
 & vLLM & L20, random $\beta{=}8$ & 176 & 0.65 & +0.19 [+0.05, +0.34] & 0.30 & \ensuremath{-}0.24 [\ensuremath{-}0.37, \ensuremath{-}0.11] & 0.99 \\
 & vLLM & L15, $\beta{=}2$ & 176 & 0.35 & \ensuremath{-}0.11 [\ensuremath{-}0.19, \ensuremath{-}0.01] & 0.60 & +0.06 [\ensuremath{-}0.01, +0.14] & 1.00 \\
 & vLLM & L15, random $\beta{=}2$ & 176 & 0.51 & +0.05 [\ensuremath{-}0.06, +0.14] & 0.45 & \ensuremath{-}0.09 [\ensuremath{-}0.18, +0.00] & 0.99 \\
 & vLLM & L26, $\beta{=}2$ & 176 & 0.38 & \ensuremath{-}0.08 [\ensuremath{-}0.16, +0.00] & 0.60 & +0.06 [\ensuremath{-}0.02, +0.14] & 1.00 \\
 & vLLM & L26, random $\beta{=}2$ & 176 & 0.46 & +0.000 [\ensuremath{-}0.080, +0.080] & 0.49 & \ensuremath{-}0.05 [\ensuremath{-}0.10, +0.02] & 1.00 \\
 & vLLM & L15, $\beta{=}4$ & 176 & 0.43 & \ensuremath{-}0.03 [\ensuremath{-}0.12, +0.06] & 0.55 & +0.017 [\ensuremath{-}0.051, +0.085] & 1.00 \\
 & vLLM & L15, $\beta{=}8$ & 176 & 0.27 & \ensuremath{-}0.19 [\ensuremath{-}0.29, \ensuremath{-}0.11] & 0.70 & +0.16 [+0.07, +0.26] & 1.00 \\
 & vLLM & L15, random $\beta{=}8$ & 176 & 0.51 & +0.05 [\ensuremath{-}0.05, +0.14] & 0.46 & \ensuremath{-}0.07 [\ensuremath{-}0.16, +0.01] & 0.99 \\
\bottomrule
\end{tabular}}
\caption{\textbf{All steering conditions} (held-out unit prompts, $n=1$, $K=8$). Converts: share stating the
conversion; $\Delta$: paired change (bootstrap CI); control acc.: container prompts. $\beta$ in units of the
wrong--correct gap; Qwen3-8B doses $\beta\geq4$ were exploratory here. We later fixed $\beta=4$ for the prospective test.}
\label{tab:steer}
\end{table*}

\begin{table}[t]
\centering\footnotesize
\setlength{\tabcolsep}{3pt}
\fitto{\columnwidth}{\begin{tabular}{llcc}
\toprule
model & held-out pair & converts & correct \\
\midrule
Qwen2.5-Math & inches / feet & 1.00 $\to$ 0.21 & 0.04 $\to$ 0.79 \\
Qwen2.5-Math & minutes / hours & 0.92 $\to$ 0.00 & 0.17 $\to$ 1.00 \\
Qwen2.5-Math & ounces / pounds & 0.57 $\to$ 0.05 & 0.47 $\to$ 0.95 \\
Qwen3-8B ($\beta{=}2$) & inches / feet & 0.67 $\to$ 0.50 & 0.38 $\to$ 0.29 \\
Qwen3-8B ($\beta{=}2$) & minutes / hours & 0.79 $\to$ 0.62 & 0.12 $\to$ 0.17 \\
Qwen3-8B ($\beta{=}2$) & ounces / pounds & 0.33 $\to$ 0.25 & 0.68 $\to$ 0.68 \\
Qwen3-8B ($\beta{=}2$) & cm / m & 0.77 $\to$ 0.46 & 0.21 $\to$ 0.46 \\
\bottomrule
\end{tabular}}
\caption{\textbf{Leave-one-pair-out.} Direction fitted without the pair, tested on its held-out prompts
(none $\to$ $-$use).}
\label{tab:transfer}
\end{table}

\begin{table*}[t]
\centering\footnotesize
\fitto{\textwidth}{\begin{tabular}{llcccc}
\toprule
model and dose & task & $n$ & accuracy, none & accuracy, $-$use & $\Delta$ (points) [95\% CI] \\
\midrule
Qwen2.5-Math, $\beta{=}2$ & one-step conversion & 384 & 100.0 & 99.7 & \ensuremath{-}0.3 [\ensuremath{-}0.8, +0.0] \\
Qwen2.5-Math, $\beta{=}2$ & multi-step conversion & 288 & 97.2 & 95.5 & \ensuremath{-}1.7 [\ensuremath{-}3.5, \ensuremath{-}0.3] \\
Qwen2.5-Math, $\beta{=}2$ & GSM8K-test & 400 & 96.8 & 95.8 & \ensuremath{-}1.0 [\ensuremath{-}2.2, +0.0] \\
Qwen3-8B, $\beta{=}4$ & one-step conversion & 384 & 100.0 & 100.0 & +0.0 [+0.0, +0.0] \\
Qwen3-8B, $\beta{=}8$ & one-step conversion & 384 & 100.0 & 100.0 & +0.0 [+0.0, +0.0] \\
Qwen3-8B, $\beta{=}4$ & multi-step conversion & 288 & 97.2 & 96.5 & \ensuremath{-}0.7 [\ensuremath{-}1.7, +0.0] \\
Qwen3-8B, $\beta{=}4$ & GSM8K-test & 400 & 94.0 & 94.8 & +0.8 [\ensuremath{-}1.2, +2.8] \\
Qwen3-8B, $\beta{=}8$ & multi-step conversion & 288 & 97.2 & 94.8 & \ensuremath{-}2.4 [\ensuremath{-}5.6, \ensuremath{-}0.3] \\
Qwen3-8B, $\beta{=}8$ & GSM8K-test & 400 & 94.0 & 88.2 & \ensuremath{-}5.8 [\ensuremath{-}8.3, \ensuremath{-}3.0] \\
\bottomrule
\end{tabular}}
\caption{\textbf{Specificity.} Accuracy without and with $-$use. One-step: 48 prompts; multi-step: 72; GSM8K:
400 problems. Pre-registered margin: 5 points.}
\label{tab:spec}
\end{table*}

\section{Stories and natural problems}\label{sec:natural}

\paragraph{Forty-eight new stories.} An independent LLM author wrote story frames from a fixed brief, and we kept
\PfourFrames{} after screening by hand, eight for each new pair: a café's drink special, a camper awning repair, a team
treasurer's budget, a telecom installation, and so on. On each we built the convertible, container and stated versions.
The results reproduce the single template. Unprompted conversions occur in \PfourSQwenFrames{} and
\PfourSGemmaFrames{} of the \PfourFrames{} stories in Qwen3-8B and Gemma-3-12B, stating the conversion raises them, and
zeroing the heads found on the original template removes \PfourSMathDrop\%, \PfourSQwenDrop\% and \PfourSGemmaDrop\% of
them, against \PfourSMathStatedDrop\%, \PfourSQwenStatedDrop\% and \PfourSGemmaStatedDrop\% of those on the versions
that state the factor.
Patching on the new stories finds the same heads: \PfourSMathOverlap, \PfourSQwenOverlap{} and \PfourSGemmaOverlap{} of
the five strongest coincide with those found before.

\paragraph{Natural problems.}
 We scanned \PfourMined{} problems from \PfourSources{} public
sets; \PfourJudged{} mention two units with a well-known conversion. An LLM judge, validated against blind hand labels
(agreement \PfourJudgeAgree, $\kappa=\PfourJudgeKappa$ on a held-out set), followed by a hand audit, found
\PfourNaturalTraps{} problem in which two convertible units are counted as plain amounts. Problem writers avoid the
pattern, which is one reason standard benchmarks do not see this error.

\paragraph{Stated rules are followed.} Natural problems do contain a relative of it:
the problem fixes a count in place of a well-known default (``works 5 days a week'', ``a 9-hour day''). On
\PfourNOverride{} hand-confirmed problems of this kind, the default answer (7 days, 24 hours, 52 weeks) appears in
\PfourNMathDefault\%, \PfourNQwenDefault\% and \PfourNGemmaDefault\% of samples, against our prediction that it would
intrude. The models do err more on these problems than on matched ones that need the standard factor (accuracy
\PfourNMathAcc, \PfourNQwenAcc{} and \PfourNGemmaAcc{} against \PfourNMathCtrlAcc, \PfourNQwenCtrlAcc{} and
\PfourNGemmaCtrlAcc), but their errors misread the problem's structure; they do not bring in the default. A stated
relation, even a false one, is also mostly followed: changing only the stated factor in \PfourCFPairs{} natural
problems (``there are 10 ounces in a pound'') lowers accuracy from \PfourCFMathReal{} to \PfourCFMathCf{} in
Qwen2.5-Math, almost entirely through the real factor, and little in the other two models.

The picture is consistent. The model reaches for what it knows where the problem leaves open how its quantities
relate, and that unprompted reach is what the use decision and its heads control. Where the problem states the
relation or its own rule, the model follows it.

\section{Levers in full}\label{app:leversall}

This appendix gives the full results summarised in \S\ref{sec:levers}.

\paragraph{Stating the rule helps most often.} We added five sentences, with texts fixed in advance, to the held-out
trap items (three models, \ChainPhraseN{} cells). A sentence stating the rule (``think about what has to be at the
destination'', ``follow the everyday meaning of the specification'') lowers the error in \ChainRuleHelps{} of
\ChainPhraseN{} cells, most where the error is large. It raises the error in floor numbering (Qwen3-8B \ChainLocBase{}
$\to$ \ChainLocRule, Gemma \ChainLocGemmaBase{} $\to$ \ChainLocGemmaRule), where the models misstate the convention
(Appendix~\ref{sec:boundary}).

\paragraph{Naming the familiar fact cuts both ways.} Naming the fact and then the rule (``A distance like this is
usually walked. But think about\ldots'') lowers the error in \ChainFactLower{} cells and below the rule alone in
\ChainFactBeatsRule. It nearly removes the error in the car wash and in code (Qwen3-8B: \ChainSitBase{} $\to$
\ChainSitFact{}, rule alone \ChainSitRule; \ChainCodeBase{} $\to$ \ChainCodeFact). But it raises the error in floor
numbering and puzzles (\ChainFactBackfires{} cells), and in unit conversion the same construction multiplies
conversions (Appendix~\ref{app:levers}).

\paragraph{Other additions.} A generic caution (``use only the information given in the problem'') lowers the error in
\ChainOnlyGivenLower{} cells, mostly by little, and asking the model to state its assumptions raises it in
\ChainAssumeBackfires. Asking the applicability question before solving makes the model state the condition first. It
lowers the error by at least a quarter in \PsixKFiveHold{} of \PsixKFiveN{} cells (car wash: \CfSitGemmaBase{} $\to$
\CfSitGemmaFirst{} in Gemma, \CfSitQwenBase{} $\to$ \CfSitQwenFirst{} in Qwen3-8B; namesakes: \CfNamQwenBase{} $\to$
\CfNamQwenFirst). It backfires in unit conversion and floor numbering (\CfUnitQwenBase{} $\to$ \CfUnitQwenFirst{} and
\CfLocQwenBase{} $\to$ \CfLocQwenFirst). And a condition stated in the problem can still go unused
(\S\ref{sec:conditional}). Telling the model supplies information; it does not make the model use it.

\paragraph{Scale adds facts more reliably than conditions.} Across Qwen3 sizes (8B, 14B, 32B;
Figure~\ref{fig:sweep}c) and Gemma sizes (12B, 27B), the trap error does not fall steadily with size in
\SweepScaleHold{} of \SweepScaleN{} family chains. With two or three sizes per chain, this shows no consistent
improvement from 8B to 32B, not a trend. The exception is telling. In the namesake family, the larger models know more
of the less famous people's birth years (\ScaleNamEight{} in Qwen3-8B, \ScaleNamThirtyTwo{} in Qwen3-32B) and err
less. In this range, scale adds declarative knowledge more reliably than conditional knowledge.

\paragraph{Deliberation helps.} With its thinking mode, Qwen3-8B errs less in \SweepThinkLower{} of \SweepThinkN{}
families (Figure~\ref{fig:sweep}d). In each of the three further comparisons, errors fell in at least half of the families. On the car
wash, the error falls from \ThinkQFourteenSitOff{} to \ThinkQFourteenSitOn{} with thinking in Qwen3-14B, from
\ThinkQFiveSitOff{} to \ThinkQFiveSitOn{} in Qwen3.5-9B, and from \ThinkOssSitOff{} to \ThinkOssSitOn{} with more
reasoning effort in gpt-oss-20b. Deliberation also recalls whatever is familiar. In unit conversion, thinking or more
effort \emph{raises} the error in Qwen3.5-9B (\ThinkQFiveUnitOff{} $\to$ \ThinkQFiveUnitOn) and gpt-oss-20b
(\ThinkOssUnitOff{} $\to$ \ThinkOssUnitOn), as naming the factor does (Appendix~\ref{app:levers}).

\paragraph{On the car wash, deliberation writes the check out.} A pre-registered trace analysis found this pattern in
one family of five. Qwen3-8B states that the car has to be at the destination in \ProxSitShareThink{} of its thinking
samples, against \ProxSitShareDirect{} without thinking. Samples that state it are right more often (\ProxSitAccCheck{}
against \ProxSitAccNo). Not every written check is acted on: nearly half of those samples still recommend walking
(\S\ref{sec:conditional}). Reflection helps here as it does in people \citep{frederick2005cognitive}, without supplying
the judgement it relies on.

\paragraph{Training teaches examples.} A low-rank adapter trained on the model's own correct answers learns its
trained prompts (puzzle error \ManSeenCtrl{} $\to$ \ManSeenCond) but not the same puzzles framed differently
(\ManUnseenCtrl{} $\to$ \ManUnseenCond), and nothing beyond. Adapters trained on written demonstrations for every
development prompt do generalise across framings (\DemoFrameCtrl{} $\to$ \DemoFrameCheck), but not to new puzzles. In
unit conversion, every adapter, the control included, removes the error: rehearsing the ratio template suffices there.

\paragraph{Training on the check transfers within a family.} Demonstrations that open by asking whether the familiar
fact applies (``Python's default does not match what the specification means here'') lower the error on \emph{new}
code tasks from \DemoCodeCtrl{} to \DemoCodeCheck, with licensed tasks unchanged (\DemoCodeLicCheck). The same
demonstrations without the check leave it at \DemoCodePlain. Across families, the check does not transfer as a
judgement. On the car wash the error falls from \DemoSitCtrl{} to \DemoSitCheck, but correct walking answers fall too
(\DemoSitLicCtrl{} $\to$ \DemoSitLicCheck): a general caution rather than knowledge of when.

\paragraph{Post-training moves the error in family-specific directions.} We compare OLMo-3-7B's supervised and
preference-optimised checkpoints, each with its own chat template. Preference optimisation raises the error in
\ChainDpoHold{} of \ChainDpoN{} families (namesakes, \ChainNamesSft{} $\to$ \ChainNamesDpo) and lowers it sharply in
code (\ChainCodeSft{} $\to$ \ChainCodeDpo).

\section{Unit phrasing and training}\label{app:levers}

\paragraph{Telling the model the fact makes the error more likely.} Across \LadderN{} model-modes (the eight of
\S\ref{sec:phenomenon} and six larger or newer models), stating the
conversion in the problem multiplies AC answers by \StatedLo{} to \StatedHi; a list of all six facts, by only
\ListLo{} to \ListHi; invented units with a stated factor are as potent as real ones (\InvLo{} to \InvHi), and with no factor
anywhere no model converts. Even an explicit warning does not help: when the statement of the fact is followed by
``but the ratio and the total count the amounts exactly as stated'', \DiscUpN{} of \DiscN{} model-modes convert more
often than with no statement at all (Qwen2.5-Math \DiscMathMixed{} $\to$ \DiscMathDisc). A relation that is available
and looks relevant selects the conversion plan, and since the problem now supplies it, the use direction no longer
governs it (\GateMathDisc\% and \GateQwenDisc\% fewer). Activation thus returns in a limited role: it raises the chance
that the plan is chosen at the moment of choice; it does not distract the solution as it is carried out.

\paragraph{How the request is phrased.} We compared four additions a user might make. Stating the rule (``each amount is
counted in the unit it is given in; no conversion between units is needed'') removes \RemConvQwenDrop\% and
\RemConvGemmaDrop\% of the conversions in Qwen3-8B and Gemma-3-12B; it does not help the math-specialised model, whose
conversions rise by \RemConvMathRise\%. A generic caution (``use only the information given in the problem'') removes at
most \RemOnlyMaxDrop\%. Two well-meant additions backfire in every model. Supplying the fact together with the rule (``1
pint = 2 cups, but the ratio and the total count the amounts exactly as stated'') multiplies conversions by
\RemFactLo{} to \RemFactHi, and asking the model to ``state any assumptions you make about the units'' before solving
multiplies them by \RemAssumeLo{} to \RemAssumeHi. Drawing the model's attention to the units invites the very use one wants
to prevent; only an explicit rule, without the fact, prevents it, and not in every model.

\paragraph{How the model was trained.} The error is present before any post-training: the OLMo-3-7B base model converts
in \TrainOlmoBase{} of its answers under a plain prompt. Supervised fine-tuning removes most of it (\TrainOlmoSft), and
preference optimisation brings part of it back (\TrainOlmoDpo; final model \TrainOlmoInstr), while the rate on container
prompts stays the same, so the rise is specific to this error. Instruction tuning likewise doubles it in Qwen2.5-7B
(\TrainQwenBase{} $\to$ \TrainQwenInstr). Neither scale nor more reasoning removes it: across Qwen3 sizes the rate is
\ScaleQwenEight, \ScaleQwenFourteen{} and \ScaleQwenThirtyTwo{} at 8B, 14B and 32B, and gpt-oss-20b converts more at
medium than at low reasoning effort (\EffortMed{} against \EffortLow). One reading, which these data suggest but do not
establish, is that preference data reward a model for volunteering what it knows.

\section{Other families in full}\label{app:chain}

\paragraph{More heads do not help.} We ran every step of the unit analysis on the new families. Taking
out more heads does not help: zeroing the ten strongest removes the error in \ChainKoTenHold{} of \ChainKoTenN{}
family-model cells (in namesakes it removes \ChainNamesKoTenDrop\% of the error but costs \ChainNamesKoTenLic{} points on
the famous person's own questions), and doubling them raises the error beyond random heads in \ChainAmpHold{} of
\ChainAmpN.

\paragraph{The use direction outside units.} For the use direction, whose fit needs prompts that sometimes fail and sometimes succeed, we multiplied
the development prompts by surface variants; puzzles and floor numbering yielded enough wrong-correct pairs, code and
namesakes did not. In \ChainBHold{} of the \ChainBEligible{} eligible family-model cells, both in Qwen3-8B, the
direction behaves as in unit conversion. Fitted on the development puzzles (\ChainQPuzPairs{} pairs), it lowers the
error on the held-out, \emph{different} puzzles from \ChainQPuzNone{} to \ChainQPuzUse{} (random \ChainQPuzRand) at the
pre-registered dose, and moves accuracy on their classic versions by only \ChainQPuzLic{} points; on floor numbering it lowers the error from
\ChainQLocNone{} to \ChainQLocUse{} (random \ChainQLocRand). In Gemma it removes the puzzle error only together with
the licensed answers (\ChainGPuzNone{} $\to$ \ChainGPuzUse, licensed $-$\ChainGPuzLic{} points), as in the car wash, and in
Qwen2.5-Math it does nothing (\ChainMPuzNone{} $\to$ \ChainMPuzUse). Where it works, the decision is not confined to the
first 48 tokens (\ChainQPuzEarly{} of the effect), unlike in units, although wrong and correct samples of one puzzle part
early in the response.

\section{Where the account stops}\label{sec:boundary}

An account of knowledge-driven errors is useful only if it can also say when an error is \emph{not} one.

\paragraph{9.11 versus 9.9.} The best-known ``knowledge'' error, that 9.11 is larger than 9.9, is often blamed on
dates or software versions. Varying the integer part and the decimals in a full development grid, with integer parts near 9, we find the error
real in gpt-oss and specific to successor pairs such as X.9 versus X.11 (an excess of \DecGptLow{} and \DecGptMed{} at
low and medium effort); a version-number reading fits. Gemma shows a trace (\DecGemma{}), the Qwen models none. On a
pre-registered held-out grid with integer parts from 21 to 99 the two-decimal effect all but vanishes in gpt-oss
(\PfourDecTwoLow{} and \PfourDecTwoMed{} at low and medium effort), while a three-decimal analogue (X.99 versus X.100)
persists (\PfourDecThreeLow{} and \PfourDecThreeMed): the error is tied to familiar numbers and forms. This is a surface form generalising, not an irrelevant
association entering a solution.

\paragraph{Reliability failures on GSM templates.} A uniform search over the Five-Nines templates finds that the
failures that win a majority vote are mostly arithmetic and unnecessary rounding. The conversion error of
\S\ref{sec:phenomenon} never wins a majority, so majority-vote reliability metrics miss it, although it is systematic;
grids that switch the cue on and off find it.

\paragraph{Gaps and unstable facts.} Two families fall outside the account, and in instructive ways. In the namesake
family declarative knowledge is missing: the models do not know the less famous person's birth year, the famous
person's year fills the gap, and stating the year removes the error. In floor numbering the declarative knowledge is
unstable: the models answer a direct question about the British convention correctly, yet, told to use the city's
convention, state that ``the first floor is the ground floor''. Across all nine model configurations, models answer floor problems about New York correctly only
\SweepLocLicLo{} to \SweepLocLicHi{} of the time: they do not default to the US convention at all, so floor numbering is not a
clean test of an intruding default. Conditional failures presuppose
stable declarative knowledge; these two families show what errors look like without it.

\section{Association strength and intrusion}\label{app:assoc}

For each unit pair we measured priming strength and same-model embedding geometry before any reasoning run. Across
the six pairs, priming strength is positively related to a pair's intrusion rate in all eight model-mode settings,
but significantly so only for Gemma; with six pairs this test has little power. Repeated prospectively on nine new
pairs, the relation was positive in \PoneNPos{} of \PoneN{} model-modes (sign test $p=\PoneP$; not supported), while
the size of the conversion factor predicted better and in the opposite direction: pairs with larger factors intrude
less (rank correlations from \PoneLogFactorLo{} to \PoneLogFactorHi, negative in all \PoneLogFactorNeg).

\section{Pre-registration record}\label{app:prereg}

Every confirmatory analysis was committed before its data existed: the testbeds, predictions and analyses of both
families; the positive-control gate and the equivalence bound for the readout comparison; the probe variants and the
rule that selected the more selective probe; the steering procedure, layers, doses, random control and success
criteria for Qwen2.5-Math; and the replication on Qwen3-8B with its specificity tests. The Qwen2.5-Math steering and
all specificity tests met their criteria. The Qwen3-8B replication at the pre-registered dose did not: the effect was
in the predicted direction but its CI included zero. The dose response that followed, and the specificity checks at
the new doses, were registered as exploratory before they were run, and they fixed the dose locked for the
prospective test.

\paragraph{First study: held-out cues (\S\ref{sec:gate}).} The held-out items (six unit pairs, held-out car
destinations, ten new constraint domains), the association-guided and blind generators, the answer classifier, the
eligibility rule, the doses and the decision rules were committed, with an item manifest and a file of predictions
computed from association measures alone, before any held-out item reached a model. E2 (transfer of the use decision)
met every condition in both models. E2b (the direction ranks held-out prompts by how often they fail) held in
Qwen2.5-Math ($\rho=\EtwobRhoMath$) and failed with the opposite sign in Qwen3-8B ($\rho=\EtwobRhoQwen$). E1
(prediction of the error's content) was partially supported (5 of 8 against a threshold of 6), and held in all eight
model-modes in the situated family. Of the secondary predictions, the listed-but-unused pattern held for held-out car
errands (\PthreeHoldCar{} of \PthreeNCar{} model-modes) but not for other vehicles (\PthreeHoldVeh{} of
\PthreeNVeh) or loads (\PthreeHoldLoad{} of \PthreeNLoad), where listing helps; association strength did not rank
the new pairs (Appendix~\ref{app:assoc}); and the decimal successor effect did not survive the move to larger integer
parts (Appendix~\ref{sec:boundary}). The pre-registered blinded audit found the unit classifier below its reliability threshold; the
defect (fractional answers) and a re-analysis are recorded as a dated amendment, and the primary decision stands.

\paragraph{Second study: the decision (\S\ref{sec:gate}).} A second pre-registration fixed six further new pairs, a seven-rung
cue ladder, the windowed and forced-plan steering designs, and their decision rules. Four dated amendments, each
committed before its own runs, added the availability-versus-relevance rungs, the window sweep, the gate-specificity
tests, activation patching and the Gemma direction. Predictions that failed are reported as such: the plan prior read
at the first token did not predict single prompts outside the immediate deciders; the late window did not suffice in
Qwen3-8B; the gate did not extend to factor-stated conversions; the cue had not yet moved at the steering layer; and the
Gemma direction did not reach its required strength.

\paragraph{Third study: stories and natural problems (Appendix~\ref{sec:natural}).} A third pre-registration fixed the \PfourFrames{} screened
story frames, the natural problems and their prespecified default and real-factor answers (all hand-confirmed after an
LLM judge validated against blind hand labels), the scoring rule and the decision rules, with item hashes, before any
item reached a model. All four story predictions held in all three models. The prediction that the default would
intrude on natural problems failed in all three, which left the head test on those problems untestable; the
counterfactual-relation prediction held in one model of three. A dated amendment, committed before its runs, added the phrasing and training-stage tests of
\S\ref{sec:levers}: the rule-only phrasing met its prediction in two models of three, the fact-plus-rule phrasing
backfired as predicted in all three, and both training-stage predictions held, while their container criterion did not
(the plain-prompt base model rarely answers at all). A second amendment, committed before its runs, traced the car-wash
family (\S\ref{sec:families}): the timing prediction and both head-map predictions held; the selectivity of the
direction and the head knockout failed. Its Gemma run at the locked dose was uninformative (the dose was 3.6 times the
unit-family magnitude, and the random direction broke the model); dose and direction variants were registered as
exploratory before they ran.

\paragraph{Fourth study: seven kinds of error (\S\ref{sec:families}).} A design and an eligibility rule were committed
before a development pilot; the pre-registration, written after the pilot and before any held-out item ran, fixed the
eligible family-model pairs, the head maps, the knockout matrix and its decision rules, and the readout test. One
criterion of the eligibility rule (within-prompt variation) was dropped for the head tests, because the pilot showed
the new families' errors to be nearly deterministic per prompt; the use direction was therefore not fitted outside
units and the car wash. A scoring defect in one code task (the reference for the 0-based error did not raise an index
error) was found while checking held-out rows, fixed, and every stored sample rescored from its text before the code
knockout effects were analysed. The specificity of the unit heads held in all three models; every other family's own
knockout failed; the readout prediction held in every cell tested. A further amendment, written before
its runs, ran the full chain in the new families: ten-head knockout (held in \ChainKoTenHold{} of \ChainKoTenN{} cells), doubling the heads (held in
\ChainAmpHold{} of \ChainAmpN), the five phrasings (the rule prediction held, the fact and assumptions predictions did not), training
stages (failed; the plain-prompt comparison was uninformative and was rerun with chat templates as a dated
exploratory amendment), and the use direction from surface-varied development pools with doses fixed in advance
(selective in \ChainBHold{} of \ChainBEligible{} eligible cells, both in Qwen3-8B; the timing prediction failed where it could be tested).

\paragraph{Fifth study: three kinds of knowledge (\S\ref{sec:present}, \S\ref{sec:conditional}).} A fifth
pre-registration fixed the declarative probes, the applicability questions with their licensed checks, the
ask-first versions and the decision rules before any item ran. Declarative knowledge met its criterion in
six of \PsixKOneN{} cells (counted from Table~\ref{tab:knowledge}); the applicability judgement in \PsixKTwoHold{} of \PsixKTwoN{} (predicted:
half); the dissociation between the judgement and deployment in 9 of the 10 cells where it is reported,
mostly through fixed ``no'' answers; the item-level link in \PsixKFourHold{} of \PsixKFourN; asking first helped in
\PsixKFiveHold{} of \PsixKFiveN.

\paragraph{Sixth study: knowledge profiles across models (\S\ref{sec:conditional}, \S\ref{sec:levers}).} A sixth
pre-registration fixed the wordings, the signal-detection scoring, the models and the predictions before any item ran.
Bias-corrected discrimination fell short of $d'=1.5$ in \SweepDLowHold{} of \SweepDLowN{} cells (predicted: at least
half); wording sensitivity, predicted in at least half, appeared in \SweepWordHold{} cells (the judgement is robust to
wording); the trap error did not fall steadily with size in \SweepScaleHold{} of \SweepScaleN{} chains (predicted); the
pass@8 gap held in \SweepPassHold{} of \SweepPassN{} cells, and unit pass@8 was at least \SweepUnitPassLo{} (predicted);
the prediction that thinking would not reliably reduce the error failed (lower in \SweepThinkLower{} of
\SweepThinkN{} families). Six defective car-wash probes of the fact the trap needs (one naming
the wrong vehicle, five about carried goods that did not probe the needed fact) were found after the analyses and
removed from all of them.

\paragraph{Seventh study: training and reasoning traces (\S\ref{sec:levers}).} A seventh pre-registration fixed the
adapters, their data (the model's own correct development answers), the held-out and transfer evaluation, and the
reasoning-trace patterns before any run. The in-family training prediction failed (no family reached a 30\% reduction;
units fell by \TrUnitRel\%), the car-wash transfer did not occur, and namesakes did not improve (as predicted). A
manipulation check added after the held-out results showed that the adapter had learned its trained prompts. The
reasoning-trace prediction held in one family of five (the car wash).

\paragraph{Eighth study: thinking in more models and written demonstrations (\S\ref{sec:levers}).} An eighth
pre-registration fixed the model pairs, the three adapters (with check, without, control; written demonstrations for
every development prompt) and their evaluation before any run. Thinking or more effort lowered the trap error in at
least half of the families in all \ThinkPairsN{} pairs (predicted). Neither demonstration adapter reached the in-family
criterion in two of three families (units could not discriminate: every adapter removed the error); the car-wash
transfer occurred but with a loss on licensed items; the reframing check held for both.

\end{document}